\documentclass[10pt,twocolumn,letterpaper]{article}

\usepackage[pagenumbers]{cvpr} 

\usepackage{booktabs}
\usepackage{multirow}
\usepackage{tabularx}
\usepackage{array}
\usepackage{adjustbox}

\definecolor{cvprblue}{rgb}{0.21,0.49,0.74}
\usepackage[pagebackref,breaklinks,colorlinks,allcolors=cvprblue]{hyperref}

\def\confName{CVPR}
\def\confYear{2027}

\title{Booster++: Structured Context Learning for Local Descriptor Enhancement}

\author{
    Wenhao Lin$^{1}$ \quad
    Cong Guo$^{1}$ \quad
    Yu Wu$^{1}$ \quad
    Kan Ren$^{1,2}$\thanks{Corresponding author.}\\
    $^{1}$Jiangsu Key Laboratory of Visual Sensing and Intelligent Perception\\
    $^{2}$State Key Laboratory of Extreme Environment Optoelectronic\\
    Dynamic Measurement Technology and Instrument\\
    Nanjing University of Science and Technology, Nanjing, China\\
    {\tt\small
    \{linwenhao,guocong,wuyu,k.ren\}@njust.edu.cn}
}

\begin{document}
\maketitle
\begin{abstract}
Local feature matching is fundamental to geometric vision, yet local descriptors often lose distinctiveness under significant viewpoint and illumination changes or repetitive visual patterns. Stronger feature extractors and sophisticated matching networks can improve robustness, but often incur higher computational costs and integration complexity. Descriptor enhancement offers a lightweight alternative by refining existing descriptors without modifying downstream processing pipelines. However, existing methods rely on simplified context aggregation, limiting access to diverse contextual information for individual descriptors. To address this limitation, we propose Booster++, a lightweight descriptor enhancer based on structured context learning. Our approach organizes local features into a compact set of image-adaptive contextual primitives and models interactions among them. The feature-to-primitive associations further guide selective retrieval of relevant context for each descriptor. Extensive experiments show that Booster++ consistently improves different types of local descriptors. It enables real-time descriptor enhancement on resource-constrained devices while achieving higher accuracy and greater computational efficiency than existing descriptor enhancement methods.
\end{abstract}
\section{Introduction}
\label{sec:intro}

\begin{figure}[t]
    \centering
    \includegraphics[width=\linewidth]{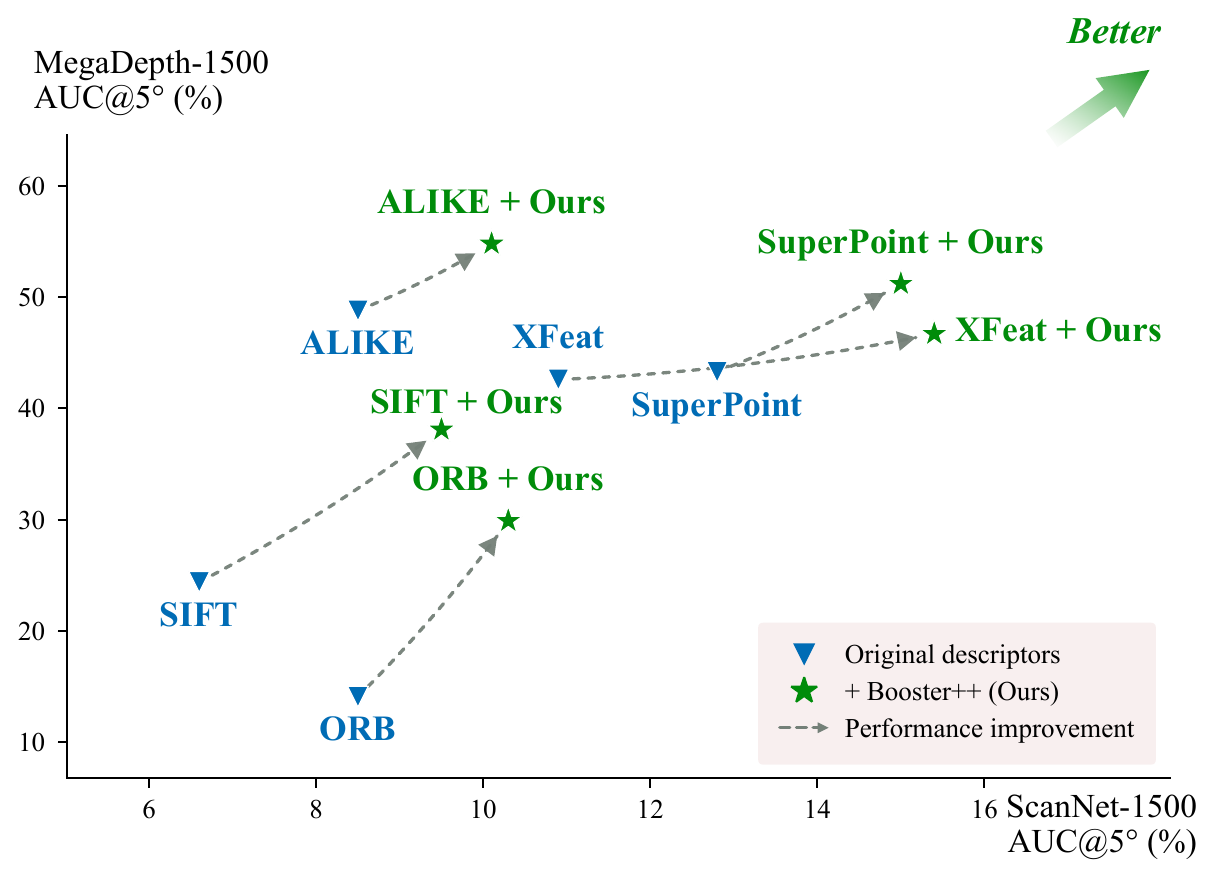}
    \caption{\textbf{Booster++ consistently improves the performance of diverse local descriptors.} We compare the relative pose estimation results of original and enhanced descriptors.}
    \label{fig:descriptor_auc_comparison}
\end{figure}

Local feature matching is fundamental to geometric vision tasks such as structure-from-motion (SfM)~\cite{sfm}, simultaneous localization and mapping (SLAM)~\cite{ORBSLAM3_TRO,ORB-SLAM2}, and visual localization~\cite{hloc}. In sparse matching pipelines, local descriptors encode the appearance around detected keypoints and serve as the basis for establishing correspondences across images. Despite advances in handcrafted and learning-based descriptors~\cite{Sift,orb,detone2018superpoint,potje2024xfeat,Zhao2022ALIKE,Zhao2023ALIKED,tyszkiewicz2020disk,edstedt2024dedode,edstedt2024dedodev2,r2d2}, significant viewpoint and illumination changes alter the appearance of corresponding regions, while repetitive patterns can produce similar descriptors at unrelated locations, leading to ambiguous matches.

In practical visual systems, particularly on resource-constrained platforms, improving local feature matching requires balancing accuracy, computational cost, and ease of deployment. More powerful feature extractors and sophisticated matching networks can improve matching performance, but often introduce additional computation and require modifications to existing pipelines~\cite{potje2024xfeat,sarlin2020superglue,sun2021loftr}. Descriptor enhancement~\cite{wang2022featurebooster,Desc++} offers an alternative by refining existing local descriptors without modifying downstream processing pipelines.

Recent descriptor enhancement methods~\cite{wang2022featurebooster,Desc++} incorporate contextual information from other keypoints to refine local descriptors. However, their simplified context aggregation, designed to limit computational cost, can obscure distinct contextual patterns and restrict how individual descriptors access relevant information. This motivates a more effective way to organize and utilize diverse contextual information while maintaining computational efficiency.

To this end, we propose Booster++, a lightweight descriptor enhancer based on structured context learning. Our approach organizes local features into a compact set of image-adaptive contextual primitives and models interactions among them. The feature-to-primitive associations are further leveraged to guide selective retrieval, allowing each descriptor to incorporate feature-specific context.

We evaluate Booster++ with handcrafted descriptors (SIFT~\cite{Sift}, ORB~\cite{orb}) and lightweight learning-based descriptors (SuperPoint~\cite{detone2018superpoint}, XFeat~\cite{potje2024xfeat}, ALIKE~\cite{Zhao2022ALIKE}) 
across relative pose estimation, homography estimation, and visual localization. The results reveal substantial performance gains across different descriptors and evaluation tasks, as illustrated in Fig.~\ref{fig:descriptor_auc_comparison}. Benefiting from its efficient context organization, Booster++ enables real-time descriptor enhancement on resource-constrained hardware, processing 4096 local features in just 23 ms on an NVIDIA Jetson AGX Orin 64GB (30W mode), with up to approximately 4$\times$ faster inference than existing methods.

Our main contributions are summarized as follows:
\begin{itemize}
    \item We propose Booster++, a lightweight framework for enhancing different types of local descriptors, without modifying downstream processing pipelines. Its efficient design enables real-time descriptor enhancement on resource-constrained devices.

    \item We develop a structured context learning mechanism that organizes contextual information through interacting primitives and leverages feature-to-primitive associations to guide selective context retrieval for individual descriptors.
    
    \item Extensive experiments across multiple vision tasks demonstrate consistent performance improvements across different descriptors. Compared with existing descriptor enhancement methods, Booster++ achieves higher overall accuracy and computational efficiency.
\end{itemize}

\section{Related Work}
\label{sec:Related_Work}

\noindent\textbf{Local feature matching.}
Conventional sparse matching pipelines typically involve three stages: keypoint detection, feature description, and feature matching. Handcrafted local features, such as SIFT~\cite{Sift} and ORB~\cite{orb}, remain widely used, while learning-based detectors and descriptors have been extensively explored~\cite{detone2018superpoint,tyszkiewicz2020disk,edstedt2024dedode,wang2021p2net,r2d2,Zhao2022ALIKE,Zhao2023ALIKED,potje2024xfeat,edstedt2024dedodev2}. Recent lightweight methods~\cite{Zhao2022ALIKE,potje2024xfeat,Zhao2023ALIKED,ZippyPoint} further focus on reducing computational costs while maintaining matching performance.

Given extracted descriptors, conventional matching typically relies on nearest-neighbor search with Lowe's ratio test~\cite{Sift}, followed by geometric verification using RANSAC~\cite{RANSAC}. Such approaches establish initial correspondences primarily through descriptor similarity, without explicitly modeling contextual relationships among keypoints. Learning-based matchers, including SuperGlue~\cite{sarlin2020superglue} and LightGlue~\cite{lindenberger2023lightglue}, incorporate contextual interactions to establish correspondences, while OmniGlue~\cite{jiang2024omniglue} leverages foundation model features to improve generalization. Dense and semi-dense methods~\cite{edstedt2023dkm,edstedt2024roma,sun2021loftr,wang2024eloftr,lu2025jamma} further extend learned correspondence estimation beyond conventional sparse matching pipelines. Unlike descriptor enhancement, these approaches primarily improve the matching process rather than the descriptors themselves.

\noindent\textbf{Descriptor enhancement.}
Early studies explored transformations of existing descriptors to improve matching performance. RootSIFT~\cite{rootsift} applies a simple normalization and square-root transformation to SIFT descriptors. SConE~\cite{SConE} incorporates neighboring keypoints and their spatial layouts to construct context-aware descriptors. ContextDesc~\cite{luo2019contextdesc} further integrates visual and geometric context, requiring an additional CNN to extract high-level image features. More recently, FeatureBooster~\cite{wang2022featurebooster} introduces a lightweight enhancement network that operates on existing descriptors and keypoint geometry. It replaces Multi-Head Attention (MHA) in a vanilla Transformer~\cite{transformer} with an Attention-Free Transformer (AFT)~\cite{zhai2021attentionfreetransformer} for efficient global context aggregation. Desc++~\cite{Desc++} combines attention-free global aggregation with Mamba~\cite{gu2024mambalineartimesequencemodeling} to model sequential dependencies among spatially ordered keypoints. In contrast, Booster++ organizes local features into multiple image-adaptive contextual primitives and leverages feature-to-primitive associations to guide selective context retrieval.

\section{Method}

\subsection{Overview}
Given $N$ local features extracted from an image, we denote their descriptors and corresponding keypoint attributes as $\mathbf{D}=[\mathbf{d}_1,\ldots,\mathbf{d}_N]^\top\in\mathbb{R}^{N\times D}$ and $\mathbf{P}=[\mathbf{p}_1,\ldots,\mathbf{p}_N]^\top\in\mathbb{R}^{N\times G}$, respectively, where $D$ and $G$ are their respective dimensions. Each $\mathbf{p}_i$ contains the 2D keypoint coordinates $(x_i,y_i)$ and, when available, additional attributes such as detection confidence, orientation, and scale. Without access to the original image, Booster++ enhances the descriptors through a lightweight network $f_\theta$:
\begin{equation}
\hat{\mathbf{D}} = f_{\theta}(\mathbf{D}, \mathbf{P}),
\label{eq:descriptor_enhancement}
\end{equation}
where $\hat{\mathbf{D}}\in\mathbb{R}^{N\times D}$ preserves the original descriptor dimensionality and keypoint correspondence, allowing the enhanced descriptors to directly replace the original ones in downstream processing pipelines.

\begin{figure*}[t]
    \centering
    \includegraphics[width=\textwidth]{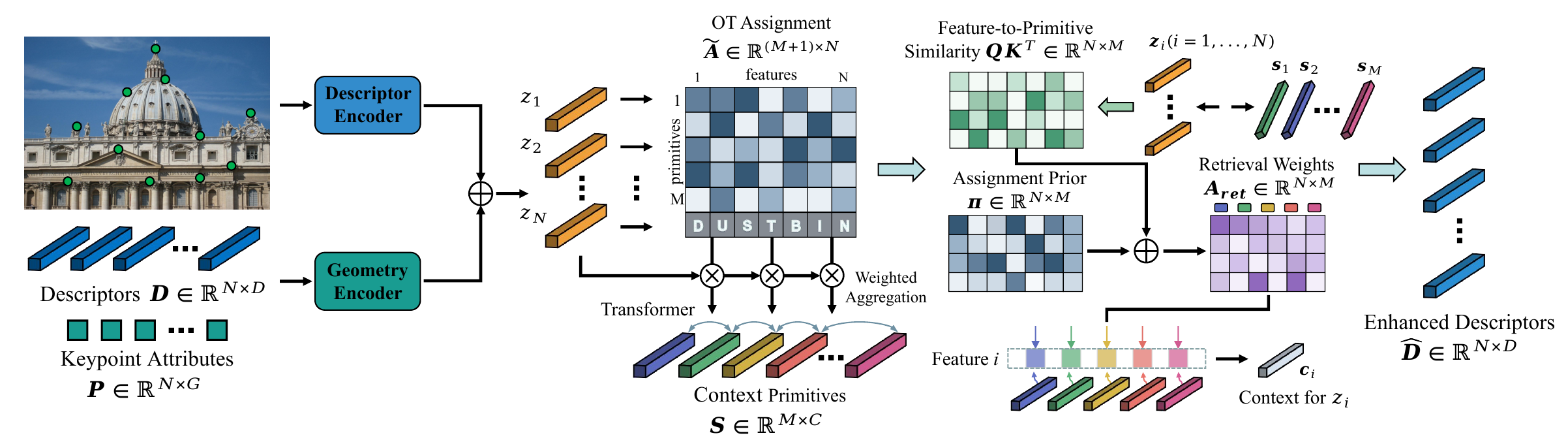}
    \caption{\textbf{Overview of Booster++.} Encoded local features are aggregated into contextual primitives through optimal transport assignments. After primitive interaction, feature-to-primitive assignments and similarities jointly guide selective context retrieval for descriptor enhancement.}
    \label{fig:overview}
\end{figure*}

As illustrated in Fig.~\ref{fig:overview}, Booster++ first encodes local descriptors and keypoint attributes into joint feature embeddings. Optimal transport (OT) then assigns these embeddings to a compact set of image-adaptive contextual primitives, constructed through feature aggregation. The primitives further interact to model dependencies across feature groups. The learned assignments and similarities between local features and contextual primitives jointly guide selective context retrieval for each descriptor. Finally, the retrieved context is integrated into the local feature embeddings, yielding enhanced descriptors.

\subsection{Feature Encoding}
To obtain geometry-aware feature embeddings, we incorporate keypoint attributes into local descriptors. Each descriptor $\mathbf{d}_i$ is first projected into a $C$-dimensional embedding $\mathbf{h}_i$ through a multilayer perceptron (MLP):
\begin{equation}
\mathbf{h}_i = \operatorname{MLP}_{d}(\mathbf{d}_i).
\label{eq:descriptor_encoding}
\end{equation}
When necessary, an additional projection aligns the descriptor dimensionality with the input dimension of $\operatorname{MLP}_{d}$.

For keypoint attributes, we adopt learnable Fourier encoding~\cite{Fourier}. Specifically, we form $T$ attribute groups $\{\mathbf{g}_i^{(t)}\}_{t=1}^{T}$ from $\mathbf{p}_i$, comprising normalized keypoint coordinates and other available attributes. For handcrafted descriptors, scale and orientation are represented using logarithmic scale and sine-cosine components, respectively. Each group is independently mapped into Fourier features:
\begin{equation}
\boldsymbol{\gamma}_i^{(t)}
= \frac{1}{\sqrt{d_t}}
\begin{bmatrix}
\cos(\mathbf{W}_t\mathbf{g}_i^{(t)})\\
\sin(\mathbf{W}_t\mathbf{g}_i^{(t)})
\end{bmatrix},
\label{eq:fourier_encoding}
\end{equation}
where $\mathbf{g}_i^{(t)}\in\mathbb{R}^{G_t}$ denotes the $t$-th attribute group, $\mathbf{W}_t\in\mathbb{R}^{(d_t/2)\times G_t}$ is a learnable projection matrix, and $d_t$ is the corresponding Fourier feature dimension. The encoded groups are concatenated and projected into a $C$-dimensional geometric embedding $\mathbf{q}_i$:
\begin{equation}
\mathbf{q}_i = \operatorname{MLP}_{p}\left(
\left[
(\boldsymbol{\gamma}_i^{(1)})^\top,
\ldots,
(\boldsymbol{\gamma}_i^{(T)})^\top
\right]^\top
\right).
\label{eq:keypoint_encoding}
\end{equation}
Finally, the descriptor and geometric embeddings are combined through element-wise addition:
\begin{equation}
\mathbf{z}_i = \mathbf{h}_i + \mathbf{q}_i.
\label{eq:feature_fusion}
\end{equation}
The resulting joint embeddings $\mathbf{Z}=[\mathbf{z}_1,\ldots,\mathbf{z}_N]^\top\in\mathbb{R}^{N\times C}$ are used for subsequent structured context learning.

\subsection{Structured Context Learning}
Although the preceding feature encoding combines descriptor content and keypoint geometry, each feature is processed independently, without modeling relationships among keypoints. Existing descriptor enhancement methods~\cite{wang2022featurebooster,Desc++} employ AFT-Simple~\cite{zhai2021attentionfreetransformer} to efficiently aggregate information across local features. Specifically, AFT-Simple aggregates key-weighted values into a single shared representation, which is then modulated by feature-specific queries. However, this shared aggregation does not explicitly preserve distinct contextual structures for individual features to access. We therefore organize local features into a compact set of contextual primitives that can be selectively accessed during descriptor enhancement.

\noindent\textbf{Context construction.}
Given the encoded features $\mathbf{Z}$, we introduce $M$ learnable cluster prototypes $\mathbf{B}=[\mathbf{b}_1,\ldots,\mathbf{b}_M]^\top\in\mathbb{R}^{M\times C}$, where $M\ll N$.  We compute the initial feature-to-cluster score matrix $\mathbf{L}= [\ell_{mi}] \in\mathbb{R}^{M\times N}$ as:
\begin{equation}
\ell_{mi} =
\frac{\operatorname{sim}(\mathbf{W}_{a}\mathbf{z}_i,\mathbf{b}_m)}{\tau},
\label{eq:cluster_similarity}
\end{equation}
where $\mathbf{W}_{a}\in\mathbb{R}^{C\times C}$ is a learnable projection matrix, $\operatorname{sim}(\cdot,\cdot)$ denotes cosine similarity, and $\tau$ is a temperature parameter.

A straightforward approach is to independently normalize each feature's assignment scores across clusters using softmax:
\begin{equation}
u_{mi} =
\frac{\exp(\ell_{mi})}
{\sum_{k=1}^{M}\exp(\ell_{ki})},
\quad
\sum_{m=1}^{M}u_{mi}=1,
\label{eq:softmax_assignment}
\end{equation}
where $\mathbf{U}=[u_{mi}]\in\mathbb{R}^{M\times N}$ denotes the resulting assignment. However, softmax assignment does not constrain the total weight assigned to each cluster, potentially favoring a few clusters while leaving others underutilized.

Inspired by SALAD~\cite{SALAD}, we instead formulate feature assignment as an optimal transport problem, imposing mass constraints on both the feature and cluster sides. 
We further introduce a dustbin as an auxiliary assignment slot to accommodate features poorly matched to the learned clusters. To this end, we compute a dustbin score $\beta_i = \mathbf{w}_{\beta}^{\top}\mathbf{z}_i$ for each feature using a learnable projection. The score vector $\boldsymbol{\beta}=[\beta_1,\ldots,\beta_N]^\top\in\mathbb{R}^{N}$ is appended to $\mathbf{L}$, yielding the augmented score matrix:
\begin{equation}
\widetilde{\mathbf{L}} =
\begin{bmatrix}
\mathbf{L}\\
\boldsymbol{\beta}^{\top}
\end{bmatrix}
\in\mathbb{R}^{(M+1)\times N},
\label{eq:dustbin_similarity}
\end{equation}
Following SuperGlue~\cite{sarlin2020superglue}, we apply the Sinkhorn algorithm~\cite{sinkhorn1967concerning,cuturi2013sinkhorn} to $\widetilde{\mathbf{L}}$ to obtain the initial assignment
$\widetilde{\mathbf{A}}^{(0)}
\in\mathbb{R}_{\geq 0}^{(M+1)\times N}$,
which approximately satisfies:
\begin{equation}
\widetilde{\mathbf{A}}^{(0)}\mathbf{1}_N
\approx\boldsymbol{\mu},
\quad\text{and}\quad
(\widetilde{\mathbf{A}}^{(0)})^\top\mathbf{1}_{M+1}
\approx\boldsymbol{\nu},
\label{eq:ot_assignment}
\end{equation}
where the prescribed mass distributions are defined as:
\begin{equation}
\boldsymbol{\mu}=
\begin{bmatrix}
\frac{1-\rho}{M}\mathbf{1}_{M}\\
\rho
\end{bmatrix},
\quad
\boldsymbol{\nu}=\frac{1}{N}\mathbf{1}_{N}.
\label{eq:ot_marginals}
\end{equation}
Here, $\boldsymbol{\mu}\in\mathbb{R}^{M+1}$ and $\boldsymbol{\nu}\in\mathbb{R}^{N}$ specify the cluster and feature mass distributions, respectively. The parameter $\rho$ controls the mass allocated to the dustbin, while the remaining mass is uniformly distributed across the $M$ clusters.

Removing the dustbin row yields the assignment $\mathbf{A}^{(0)}\in\mathbb{R}^{M\times N}$. We then construct the contextual primitives through weighted aggregation of local features:
\begin{equation}
\mathbf{s}_m^{(0)} =
\frac{\sum_{i=1}^{N} A_{mi}^{(0)} V(\mathbf{z}_i)}
{\sum_{i=1}^{N} A_{mi}^{(0)}},
\label{eq:primitive_aggregation}
\end{equation}
where $V:\mathbb{R}^{C}\rightarrow\mathbb{R}^{C}$ denotes a learnable feature projection. Each primitive thus summarizes a group of associated local features, forming a component of the global context.

To further adapt the feature grouping to the input image, we refine the assignments using the constructed primitives as updated cluster references:
\begin{equation}
\ell_{mi}^{(1)} =
\frac{\operatorname{sim}
(\mathbf{W}_{a}\mathbf{z}_i,
\mathbf{W}_{r}\mathbf{s}_m^{(0)})}{\tau},
\label{eq:cluster_refinement}
\end{equation}
where $\mathbf{W}_{r}\in\mathbb{R}^{C\times C}$ is a learnable projection matrix. Repeating the OT assignment and feature aggregation yields the refined assignment $\mathbf{A}^{(1)}\in\mathbb{R}^{M\times N}$ and contextual primitives $\mathbf{s}_m^{(1)}\in\mathbb{R}^{C}$. 

We further employ $L$ Transformer~\cite{transformer} blocks to enable information exchange among the contextual primitives. Given $\mathbf{H}^{(0)}=[\mathbf{s}_1^{(1)},\ldots,\mathbf{s}_M^{(1)}]^\top\in\mathbb{R}^{M\times C}$, we update the contextual primitives as:
\begin{equation}
\begin{aligned}
\mathbf{R}^{(l)} &= \mathbf{H}^{(l-1)} +
\operatorname{MHA}(\operatorname{LN}(\mathbf{H}^{(l-1)})),\\
\mathbf{H}^{(l)} &= \mathbf{R}^{(l)} +
\operatorname{MLP}(\operatorname{LN}(\mathbf{R}^{(l)})),
\end{aligned}
\label{eq:primitive_interaction}
\end{equation}
where $\operatorname{LN}$ denotes layer normalization and $l=1,\ldots,L$. The final representation $\mathbf{S}=\mathbf{H}^{(L)}\in\mathbb{R}^{M\times C}$ forms the structured global context.

\noindent\textbf{Context retrieval.}
While the interacting primitives collectively represent image context, their relevance varies across local features. We therefore leverage feature-to-primitive associations to guide feature-specific context retrieval. Specifically, we obtain an assignment prior $\pi_{im}$ for each feature-primitive pair by normalizing the refined matrix $\mathbf{A}^{(1)}$ across the $M$ primitives:
\begin{equation}
\pi_{im} =
\frac{A_{mi}^{(1)}}
{\sum_{k=1}^{M}A_{ki}^{(1)}},
\label{eq:retrieval_prior}
\end{equation}
The assignment prior favors primitives associated with each feature during construction, while similarities to the primitives further determine their relevance during retrieval. Accordingly, we compute the retrieval weights as:
\begin{equation}
a_{im} =
\operatorname{softmax}_{m}\left(
\frac{\operatorname{sim}(\mathbf{W}_{q}\mathbf{z}_i,\mathbf{W}_{k}\mathbf{s}_m)}{\tau_r}
+\log\pi_{im}
\right),
\label{eq:retrieval_weights}
\end{equation}
where $\mathbf{s}_m$ is the $m$-th contextual primitive in $\mathbf{S}$, $\mathbf{W}_{q},\mathbf{W}_{k}\in\mathbb{R}^{C\times C}$ are learnable projection matrices, and $\tau_r$ is a temperature parameter. The retrieved context for each local feature is then computed as:
\begin{equation}
\mathbf{c}_i =
\sum_{m=1}^{M}a_{im}V_r(\mathbf{s}_m),
\label{eq:retrieved_context}
\end{equation}
where $V_r:\mathbb{R}^{C}\rightarrow\mathbb{R}^{C}$ denotes a learnable feature projection. Finally, we integrate the retrieved context into the local feature embeddings:
\begin{equation}
\mathbf{u}_i = \mathbf{z}_i + \operatorname{MLP}_{f}
([\mathbf{z}_i,\mathbf{c}_i,\mathbf{z}_i\odot\mathbf{c}_i]),
\label{eq:context_fusion}
\end{equation}
where $[\cdot]$ denotes concatenation and $\odot$ denotes element-wise multiplication. The resulting features are projected back to the original descriptor dimensionality $D$, followed by normalization or binarization according to the descriptor format, yielding the enhanced descriptors $\hat{\mathbf{D}}$.

\subsection{Training Objective}
For each training image pair, we establish ground-truth correspondences \(\mathcal M\) by selecting mutual nearest neighbors under bidirectional reprojection using known camera poses and depth maps. We optimize the network using a matching loss and a boosting loss.

\noindent\textbf{Matching loss.}
Given the enhanced descriptors $\hat{\mathbf{D}}^A\in\mathbb{R}^{N_A\times D}$ and $\hat{\mathbf{D}}^B\in\mathbb{R}^{N_B\times D}$, we compute their pairwise similarities $s_{ij}=\operatorname{sim}(\hat{\mathbf{d}}_i^A,\hat{\mathbf{d}}_j^B)$. We then apply softmax normalization in both matching directions~\cite{sun2021loftr} to obtain:
\begin{equation}
\begin{aligned}
p_{ij}^{A\rightarrow B} &=
\frac{\exp(s_{ij}/\tau_m)}
{\sum_{k=1}^{N_B}\exp(s_{ik}/\tau_m)},\\
p_{ji}^{B\rightarrow A} &=
\frac{\exp(s_{ij}/\tau_m)}
{\sum_{k=1}^{N_A}\exp(s_{kj}/\tau_m)},
\end{aligned}
\label{eq:dual_softmax}
\end{equation}
where $\tau_m$ is a temperature parameter. We define the matching loss as the negative log-likelihood of ground-truth correspondences in both directions:
\begin{equation}
\mathcal{L}_{\mathrm{match}} =
-\frac{1}{|\mathcal{M}|}
\sum_{(i,j)\in\mathcal{M}}
\left(
\log p_{ij}^{A\rightarrow B}
+\log p_{ji}^{B\rightarrow A}
\right).
\label{eq:matching_loss}
\end{equation}

\noindent\textbf{Boosting loss.} Following FeatureBooster~\cite{wang2022featurebooster}, we introduce a boosting loss to encourage improved performance after descriptor enhancement. For each matched feature, we estimate Average Precision (AP) using FastAP~\cite{fastap}, which replaces discrete ranking with differentiable soft histogram binning of descriptor distances. The boosting loss is defined as:
\begin{equation}
\begin{aligned}
\mathcal{L}_{\mathrm{boost}}
=\frac{1}{2|\mathcal{M}|}
\sum_{(i,j)\in\mathcal{M}}
\Bigg(
&\left[
\frac{\mathrm{AP}(\mathbf{d}_i^A)}
{\mathrm{AP}(\hat{\mathbf{d}}_i^A)}-1
\right]_{+}\\
+&\left[
\frac{\mathrm{AP}(\mathbf{d}_j^B)}
{\mathrm{AP}(\hat{\mathbf{d}}_j^B)}-1
\right]_{+}
\Bigg),
\end{aligned}
\label{eq:boosting_loss}
\end{equation}
where $\mathrm{AP}(\cdot)$ denotes the differentiable AP estimate and $[x]_{+}=\max(0,x)$. For AP supervision, candidates with reprojection errors of at most 3 pixels are positive, those with errors of at least 15 pixels are negative, and the remaining candidates are ignored.

The overall training objective is:
\begin{equation}
\mathcal{L} =
\mathcal{L}_{\mathrm{match}} +
\lambda\mathcal{L}_{\mathrm{boost}},
\label{eq:training_loss}
\end{equation}
where $\lambda$ balances the matching and boosting losses.

\noindent\textbf{Descriptor representations.} To support both floating-point and binary descriptors, we \(\ell_2\)-normalize floating-point outputs and binarize binary outputs into \(\{-1,+1\}^{D}\). For the latter, we use a straight-through estimator (STE)~\cite{STE} with a \(\tanh\) surrogate for backpropagation. 
Accordingly, the descriptor similarity used in the matching loss is defined as:
\begin{equation}
s_{ij} =
\begin{cases}
(\hat{\mathbf{d}}_i^A)^\top \hat{\mathbf{d}}_j^B,
& \text{floating-point},\\
\frac{1}{D}(\hat{\mathbf{d}}_i^A)^\top \hat{\mathbf{d}}_j^B,
& \text{binary},
\end{cases}
\label{eq:descriptor_similarity}
\end{equation}
where $D$ denotes the descriptor dimensionality. For FastAP, we compute descriptor distances as $\delta_{ij}=2-2s_{ij}$, which correspond to squared Euclidean distances for normalized floating-point descriptors and \(4H_{ij}/D\) for binary descriptors, where \(H_{ij}\) is the Hamming distance. Both distances lie in \([0,4]\), allowing a common histogram range for AP estimation.


\section{Experiments}
We evaluate Booster++ on relative pose estimation, homography estimation, and visual localization. We further conduct ablation studies to assess the contributions of key components and analyze computational efficiency. 


\subsection{Experimental Setup}
\noindent\textbf{Descriptor enhancement.}
We train separate Booster++ models for lightweight learning-based descriptors, including SuperPoint~\cite{detone2018superpoint}, ALIKE-Tiny~\cite{Zhao2022ALIKE}, and XFeat~\cite{potje2024xfeat}, as well as handcrafted descriptors, including SIFT~\cite{Sift} and ORB~\cite{orb}. The original feature extractors remain fixed during training, and the detected keypoints are unchanged. The enhanced descriptors preserve their original dimensionality and format.

\begin{table}[t]
\centering
\caption{\textbf{Architecture configurations of Booster++ for different descriptors.} $D$, $G$, and $C$ denote the descriptor, keypoint attribute, and feature embedding dimensions, respectively. Fourier Enc. specifies the encoding dimensions of each attribute group. MLP configurations specify layer dimensions, while final projection indicates input-to-output dimensions.}
\label{tab:architecture}
\scriptsize
\setlength{\tabcolsep}{2.5pt}
\renewcommand{\arraystretch}{1.0}
\resizebox{\columnwidth}{!}{
\begin{tabular}{lcccc}
\toprule
& SuperPoint~\cite{detone2018superpoint} & ALIKE~\cite{Zhao2022ALIKE} / XFeat~\cite{potje2024xfeat} & SIFT~\cite{Sift} & ORB~\cite{orb} \\
\midrule
$D$  & 256 & 64 & 128 & 256 \\
$G$  & 3 & 3  & 4 & 4 \\
$C$  & 256 & 128  & 128 & 256 \\
Fourier Enc. & 64+32 & 64+32  & 64+32+32 & 64+32+32 \\
$\mathrm{MLP}_d$ & 256-256 & 128-128  & 128-128 & 256-256 \\
$\mathrm{MLP}_p$ & 96-96-128-256 & 96-96-128-128 & 128-128-128-128 & 128-128-256-256 \\
\midrule
Final projection & $256\rightarrow256$ & $128\rightarrow64$ & $128\rightarrow128$ & $256\rightarrow256$ \\
Output processing & $\ell_2$ norm. & $\ell_2$ norm. & $\ell_2$ norm. & Binarization \\
\bottomrule
\end{tabular}
}
\end{table}

\begin{table*}[t]
\centering
\caption{\textbf{Relative pose estimation results on MegaDepth-1500~\cite{li2018megadepth} and ScanNet-1500~\cite{dai2017scannet}.} Within each descriptor group, the best results are in bold and the second-best are underlined.}
\label{tab:relative_pose}
\small
\setlength{\tabcolsep}{8pt}
\renewcommand{\arraystretch}{0.8}
\begin{tabular*}{0.9\textwidth}{@{\extracolsep{\fill}}lcccccc@{}}
\toprule
\multirow{2}{*}{\textbf{Methods}}
& \multicolumn{3}{c}{\textbf{MegaDepth-1500~\cite{li2018megadepth}}}
& \multicolumn{3}{c}{\textbf{ScanNet-1500~\cite{dai2017scannet}}} \\
\cmidrule(lr){2-4}\cmidrule(lr){5-7}
& AUC@$5^\circ$ & AUC@$10^\circ$ & AUC@$20^\circ$
& AUC@$5^\circ$ & AUC@$10^\circ$ & AUC@$20^\circ$ \\
\midrule
ORB~\cite{orb}
& 14.1 &  23.8 & 34.9 & 8.5 & 17.7 & 29.0 \\
+ FeatureBooster~\cite{wang2022featurebooster}
& 22.5 & 34.9  & 47.8 & 9.4 & 19.4 & 31.8  \\
+ Desc++~\cite{Desc++}
& \underline{27.5} & \underline{40.2}  & \underline{52.8} & \underline{9.8} & \underline{20.3} & \underline{32.1} \\
+ Booster++ (Ours)
& \textbf{29.9} & \textbf{42.9}  & \textbf{55.3} & \textbf{10.3} & \textbf{21.6} & \textbf{34.4} \\
\midrule
SIFT~\cite{Sift}
& 24.4 & 36.2  & 48.7 & 6.6 & 14.7 & 24.3 \\
+ FeatureBooster~\cite{wang2022featurebooster}
& \underline{32.2} & \underline{45.3}  & \underline{58.1} & 7.4  & 16.0 & 26.0  \\
+ Desc++~\cite{Desc++}
& 31.8 & 45.2  & 57.9 & \underline{7.6}  & \underline{16.1} & \underline{26.9}  \\
+ Booster++ (Ours)
& \textbf{38.1} &  \textbf{52.1} & \textbf{64.4} & \textbf{9.5} & \textbf{19.9} & \textbf{32.5} \\
\midrule
SuperPoint~\cite{detone2018superpoint}
& 43.3 & 56.7 & 66.9 & 12.8 & 26.4 & 41.0 \\
+ FeatureBooster~\cite{wang2022featurebooster}
& \underline{47.0} & \underline{60.4} & \underline{71.0} & 13.6 & 28.2 & \underline{43.5} \\
+ Desc++~\cite{Desc++}
& 46.5 &  59.9 & 70.9 & \underline{14.1} & \underline{28.4} & 43.3 \\
+ Booster++ (Ours)
& \textbf{51.2} & \textbf{64.2}& \textbf{74.2} & \textbf{15.0} & \textbf{30.1} & \textbf{45.8} \\
\midrule
ALIKE~\cite{Zhao2022ALIKE}
& \underline{48.8} & \underline{61.4} & \underline{71.0} & \underline{8.5} & \underline{17.6} & \underline{28.1} \\
+ Booster++ (Ours)
& \textbf{54.8} & \textbf{67.4}& \textbf{77.1} & \textbf{10.1} & \textbf{21.4} & \textbf{34.3} \\
\midrule
XFeat~\cite{potje2024xfeat}
& \underline{42.6} & \underline{56.1} & \underline{67.2} & \underline{10.9} & \underline{23.1} & \underline{37.4} \\
+ Booster++ (Ours)
& \textbf{46.7} & \textbf{60.5} & \textbf{71.4} & \textbf{15.4} & \textbf{30.8} & \textbf{47.1} \\
\bottomrule
\end{tabular*}
\end{table*}

\begin{figure*}[t]
    \centering
    \includegraphics[width=0.9\textwidth]{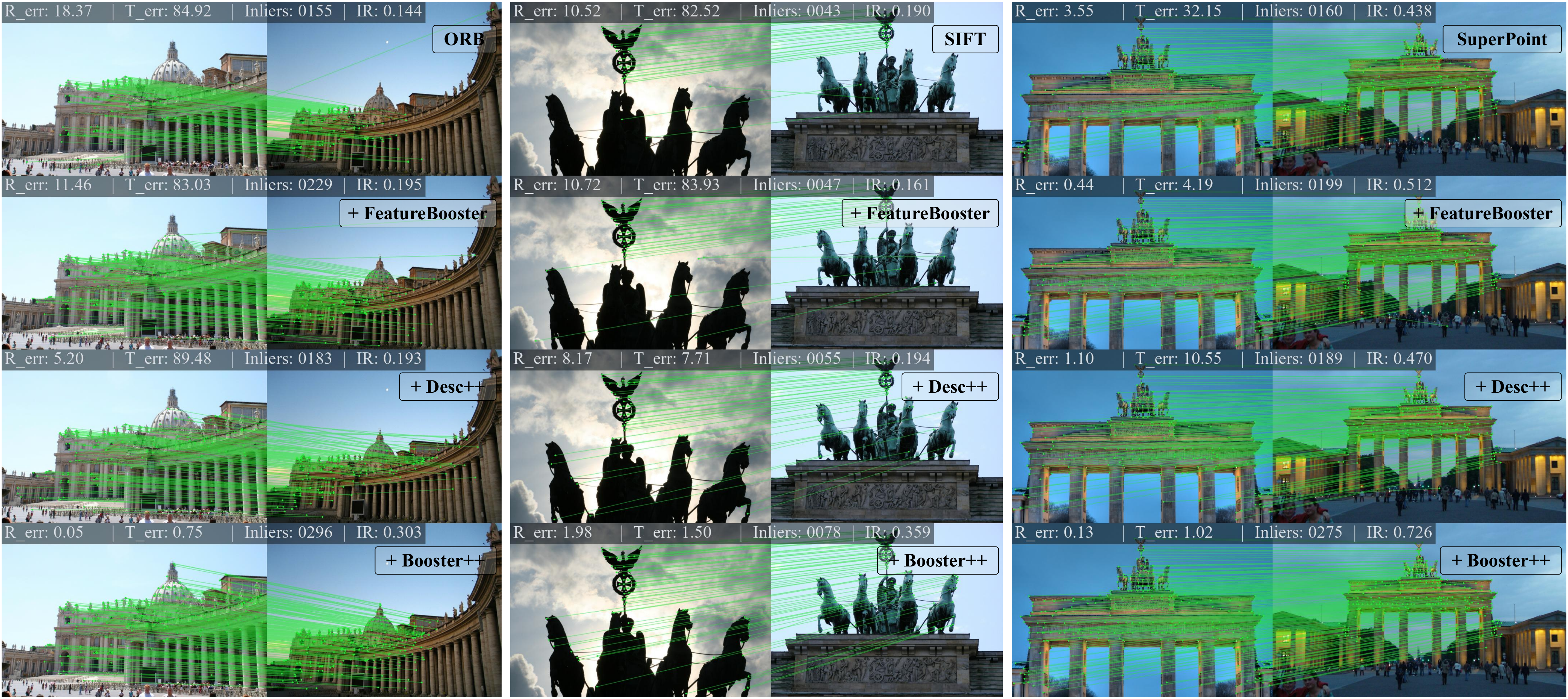}
    \caption{\textbf{Qualitative comparison on MegaDepth-1500.} \textcolor{Green}{Green} lines indicate RANSAC inlier correspondences obtained using original and enhanced descriptors. We also report the number of inliers (\#Inliers) and the inlier ratio (IR), defined as the proportion of inliers among all matches.}
    \label{fig:po}
\end{figure*}

\noindent\textbf{Architecture details.}
Architecture configurations are summarized in Tab.~\ref{tab:architecture}, with further implementation details provided in the supplementary material. We use $M=64$ contextual primitives and $L=2$ Transformer blocks. The dustbin mass is set to $\rho=0.1$, and the assignment and retrieval temperatures are set to $\tau=\tau_r=0.1$.

\noindent\textbf{Training details.} 
We train indoor and outdoor Booster++ models on ScanNet~\cite{dai2017scannet} and MegaDepth~\cite{li2018megadepth}, respectively, following the training scene splits of LoFTR~\cite{sun2021loftr}. During training, images are resized to $512\times512$, and up to 2048 local features are extracted per image. We use the AdamW~\cite{adamw} optimizer with an initial learning rate of $10^{-3}$ and a cosine learning rate schedule with linear warm-up. All models are trained for 50,000 steps with a batch size of 64 on a single NVIDIA RTX 5090 GPU. For the matching and boosting losses, we set $\tau_m=0.05$ and $\lambda=10$, respectively. 

\noindent\textbf{Baselines.}
We compare Booster++ with the original descriptors and representative descriptor enhancement methods, FeatureBooster~\cite{wang2022featurebooster} and Desc++~\cite{Desc++}. For all methods, we use up to 4,096 keypoints per image and establish correspondences using mutual nearest-neighbor (MNN) matching.

\subsection{Relative Pose Estimation}

\noindent\textbf{Setup.}
We use the MegaDepth~\cite{li2018megadepth} and ScanNet~\cite{dai2017scannet} test sets, each containing 1,500 image pairs with significant viewpoint and illumination variations in outdoor and indoor scenes, respectively. Both test sets are disjoint from the corresponding training sets. For MegaDepth, images are resized to a maximum side length of 1200 pixels, while ScanNet images use the default (VGA) resolution. Relative poses are estimated using LO-RANSAC~\cite{PoseLib}.

\noindent\textbf{Metrics.}
We report the area under the curve (AUC) of the cumulative distribution of pose errors at thresholds of $5^\circ$, $10^\circ$, and $20^\circ$~\cite{sun2021loftr,potje2024xfeat,lindenberger2023lightglue}. The pose error is defined as the maximum of the rotation and translation angular errors.

\noindent\textbf{Results.}
Tab.~\ref{tab:relative_pose} presents the relative pose estimation results. Booster++ substantially improves the performance of various local descriptors in both indoor and outdoor scenes, outperforming existing descriptor enhancement methods. The gains are particularly pronounced for handcrafted descriptors, with the AUC@5° on MegaDepth-1500 increasing from 14.1 to 29.9 for ORB and from 24.4 to 38.1 for SIFT. Fig.~\ref{fig:po} further presents qualitative examples where Booster++ achieves more geometrically consistent matches than existing methods. 
Additional comparisons are provided in the supplementary material.

\subsection{Homography Estimation}

\begin{table}[t]
\centering
\caption{\textbf{Homography estimation results on HPatches~\cite{hpatches_2017_cvpr}.} Within each descriptor group, the best results are in bold
and the second-best are underlined.}
\label{tab:homography}
\footnotesize
\setlength{\tabcolsep}{4pt}
\renewcommand{\arraystretch}{0.8}
\resizebox{\columnwidth}{!}{
\begin{tabular}{lccc|ccc}
\toprule
\multirow{2}{*}{\textbf{Methods}}
& \multicolumn{3}{c|}{\textbf{Illumination}}
& \multicolumn{3}{c}{\textbf{Viewpoint}} \\
\cmidrule(lr){2-4}\cmidrule(lr){5-7}
& @3 & @5 & @7 & @3 & @5 & @7 \\
\midrule
ORB~\cite{orb}
& 83.1 & 88.1 & 88.5 & 67.5 & 78.2 & 82.5 \\
+ FeatureBooster~\cite{wang2022featurebooster}
& \underline{88.5} & {92.7} & {93.9} & 71.8 & \underline{80.7} & \underline{84.3} \\
+ Desc++~\cite{Desc++}
& {88.1} & \underline{95.0} & \underline{96.2} & \underline{72.1} & \underline{80.7} & \textbf{84.6} \\
+ Booster++ (Ours)
& \textbf{89.2} & \textbf{95.8} & \textbf{97.7} & \textbf{72.9} & \textbf{81.4} & \textbf{84.6} \\
\midrule
SIFT~\cite{Sift}
& 84.2 & 89.2 & 90.8 & 72.5 & 81.4 & 84.3 \\
+ FeatureBooster~\cite{wang2022featurebooster}
& \underline{86.2} & \underline{92.7} & \underline{95.4} & 72.9 & \underline{83.2} & 86.1 \\
+ Desc++~\cite{Desc++}
& 85.4 & \underline{92.7} & {95.0} & \underline{73.6} & \underline{83.2} & \underline{87.1} \\
+ Booster++ (Ours)
& \textbf{88.1} & \textbf{93.5} & \textbf{95.8} & \textbf{75.0} & \textbf{85.0} & \textbf{87.5} \\
\midrule
SuperPoint~\cite{detone2018superpoint}
& 93.9 & \underline{98.5} & \underline{99.2} & 71.1 & \underline{80.7} & 85.7 \\
+ FeatureBooster~\cite{wang2022featurebooster}
& \textbf{95.4} & \underline{98.5} & \underline{99.2} & 70.4 & \underline{80.7} & \underline{86.4} \\
+ Desc++~\cite{Desc++}
& 94.2 & \underline{98.5} & 98.9 & \underline{72.1} & \textbf{82.9} & \underline{86.4} \\
+ Booster++ (Ours)
& \underline{94.6} & \textbf{99.2} & \textbf{99.6} & \textbf{74.3} & \textbf{82.9} & \textbf{86.9} \\
\midrule
ALIKE~\cite{Zhao2022ALIKE}
& \underline{93.5} & \underline{97.3} & \underline{98.1} & \underline{69.6} & \underline{78.9} & \underline{83.6} \\
+ Booster++ (Ours)
& \textbf{93.9} & \textbf{97.7} & \textbf{99.2} & \textbf{72.1} & \textbf{83.2} & \textbf{86.4} \\
\midrule
XFeat~\cite{potje2024xfeat}
& \textbf{95.0} & \textbf{98.1} & \textbf{98.9} & \underline{68.2} & \underline{81.1} & \underline{85.7} \\
+ Booster++ (Ours)
& \underline{94.6} & \textbf{98.1} & \textbf{98.9} & \textbf{73.9} & \textbf{82.5} & \textbf{87.1} \\
\bottomrule
\end{tabular}
}
\end{table}

\noindent\textbf{Setup.}
We use the HPatches~\cite{hpatches_2017_cvpr} dataset, which contains 116 image sequences with viewpoint or illumination variations. Following D2-Net~\cite{D2-Net}, we exclude eight sequences, resulting in 108 sequences for evaluation. We use the Booster++ models trained on MegaDepth~\cite{li2018megadepth} for this evaluation. Homographies are estimated using MAGSAC++~\cite{magsac++}.

\noindent\textbf{Metrics.}
Following the evaluation protocol of ALIKE~\cite{Zhao2022ALIKE}, we report Mean Homography Accuracy (MHA) at thresholds of 3, 5, and 7 pixels. 
For each image pair, we compute the mean distance between the four corners of the reference image projected by the ground-truth and estimated homographies. MHA measures the percentage of image pairs whose errors fall below a given threshold.

\noindent\textbf{Results.}
Tab.~\ref{tab:homography} presents the homography estimation results on HPatches~\cite{hpatches_2017_cvpr} under illumination and viewpoint changes. Overall, Booster++ improves the performance of all base descriptors and achieves leading results among the compared enhancement methods. The gains are particularly notable under viewpoint changes, especially for ORB and XFeat at the strictest threshold.

\begin{table*}[t]
\centering
\caption{\textbf{Visual localization results on Aachen Day-Night v1.1~\cite{zhang2021reference} and InLoc~\cite{Taira_2018_CVPR}.}
Within each descriptor group, the best results are in bold
and the second-best are underlined.}
\label{tab:visual_localization}
\small
\setlength{\tabcolsep}{8pt}
\renewcommand{\arraystretch}{0.80}
\begin{tabularx}{0.90\textwidth}{@{}l*{4}{>{\centering\arraybackslash}X}@{}}
\toprule
\multirow{3}{*}{\textbf{Methods}}
& \multicolumn{2}{c}{\textbf{Aachen Day-Night v1.1~\cite{zhang2021reference}}}
& \multicolumn{2}{c}{\textbf{InLoc~\cite{Taira_2018_CVPR}}} \\
& \multicolumn{2}{c}{$(0.25\mathrm{m},2^\circ)$ / $(0.5\mathrm{m},5^\circ)$ / $(5\mathrm{m},10^\circ)$}
& \multicolumn{2}{c}{$(0.25\mathrm{m},10^\circ)$ / $(0.5\mathrm{m},10^\circ)$ / $(1\mathrm{m},10^\circ)$} \\
\cmidrule(lr){2-3} \cmidrule(lr){4-5}
& \textbf{Day} & \textbf{Night} & \textbf{DUC1} & \textbf{DUC2} \\
\midrule

ORB~\cite{orb}
& 77.4 / 85.3 / 91.3 & 23.0 / 26.2 / 34.6
& 17.7 / 24.7 / 30.8 & 15.3 / 19.8 / 26.0 \\
+ FeatureBooster~\cite{wang2022featurebooster}
& \underline{82.2} / \underline{89.7} / \textbf{94.9} & \underline{41.4} / \underline{56.0} / \underline{71.7}
& 26.3 / 36.9 / 44.9 & \underline{32.1} / \underline{42.7} / \underline{50.4} \\
+ Desc++~\cite{Desc++}
& 80.3 / 88.1 / 93.4 & \textbf{44.5} / \textbf{56.5} / 70.2
& \underline{27.8} / \underline{40.9} / \underline{51.5} & \textbf{35.9} / \textbf{45.0} / \textbf{53.4} \\
+ Booster++ (Ours)
& \textbf{82.3} / \textbf{89.8} / \underline{94.2} & \textbf{44.5} / \textbf{56.5} / \textbf{72.3}
& \textbf{30.3} / \textbf{44.4} / \textbf{54.5} & \underline{32.1} / \textbf{45.0} / 48.9 \\
\midrule
SIFT~\cite{Sift}
& 84.2 / 92.5 / 96.8 & 43.5 / 57.1 / 69.6
& 28.3 / 39.9 / 50.5 & 21.4 / 29.0 / 38.9 \\
+ FeatureBooster~\cite{wang2022featurebooster}
& 85.1 / \underline{93.1} / 97.2 & 52.9 / 66.5 / 83.8
& 28.3 / 39.9 / 51.0 & \textbf{29.0} / \underline{37.4} / \underline{47.3} \\
+ Desc++~\cite{Desc++}
& \underline{85.3} / 93.0 / \underline{97.3} & \underline{55.5} / \underline{69.1} / \underline{85.9}
& \textbf{32.8} / \underline{44.4} / \textbf{57.6} & 26.7 / \textbf{38.9} / \underline{47.3} \\
+ Booster++ (Ours)
& \textbf{86.5} / \textbf{93.6} / \textbf{97.5} & \textbf{59.2} / \textbf{73.3} / \textbf{87.4}
& \underline{31.3} / \textbf{45.5} / \underline{54.5} & \underline{28.2} / \underline{37.4} / \textbf{49.6} \\
\midrule
SuperPoint~\cite{detone2018superpoint}
& 87.1 / 93.2 / 98.1 & 65.4 / \underline{83.8} / 94.8
& \underline{37.4} / 55.1 / 63.1 & \underline{35.1} / 55.0 / \underline{64.1} \\
+ FeatureBooster~\cite{wang2022featurebooster}
& \underline{88.1} / \underline{94.1} / \underline{98.2} & \underline{69.1} / 82.2 / \underline{96.9}
& 34.8 / \underline{55.6} / 65.7 & 32.1 / 53.4 / 63.4 \\
+ Desc++~\cite{Desc++}
& 86.4 / 92.7 / 97.3 & 64.4 / 81.2 / 94.8
& 35.4 / 52.0 / \underline{66.2} & 34.4 / \textbf{56.5} / 62.6 \\
+ Booster++ (Ours)
& \textbf{88.3} / \textbf{95.1} / \textbf{98.5} & \textbf{72.8} / \textbf{88.5} / \textbf{98.4}
& \textbf{38.9} / \textbf{57.6} / \textbf{66.7} & \textbf{37.4} / \underline{55.7} / \textbf{67.2} \\
\midrule
ALIKE~\cite{Zhao2022ALIKE}
& \underline{85.7} / \underline{92.7} / \underline{96.5} & \underline{62.8} / \underline{78.0} / \underline{89.0}
& \underline{24.2} / \underline{36.4} / \underline{48.5} & \underline{17.6} / \underline{26.0} / \underline{42.7} \\
+ Booster++ (Ours)
& \textbf{86.8} / \textbf{94.5} / \textbf{97.9} & \textbf{71.7} / \textbf{87.4} / \textbf{98.4}
& \textbf{34.8} / \textbf{50.5} / \textbf{60.1} & \textbf{29.8} / \textbf{42.7} / \textbf{55.7} \\
\midrule
XFeat~\cite{potje2024xfeat}
& \underline{84.5} / \underline{91.7} / \underline{96.8} & \underline{66.0} / \underline{85.9} / \underline{96.9}
& \underline{28.8} / \underline{42.9} / \underline{51.5} & \underline{27.5} / \underline{42.7} / \underline{51.9} \\
+ Booster++ (Ours)
& \textbf{86.0} / \textbf{93.8} / \textbf{97.8} & \textbf{69.6} / \textbf{89.5} / \textbf{98.4}
& \textbf{36.9} / \textbf{56.1} / \textbf{68.2} & \textbf{45.0} / \textbf{57.3} / \textbf{67.2} \\
\bottomrule
\end{tabularx}
\end{table*}

\subsection{Visual Localization}

\noindent\textbf{Setup.}
We evaluate visual localization on two challenging benchmarks. Aachen Day-Night v1.1~\cite{zhang2021reference} is an outdoor dataset featuring significant illumination changes between daytime and nighttime. It contains 6,697 reference images and 1,015 query images, including 824 daytime and 191 nighttime queries. InLoc~\cite{Taira_2018_CVPR} is a large-scale indoor dataset characterized by repetitive structures, textureless regions, and substantial viewpoint changes. It comprises 9,972 reference images and 329 query images with verified reference poses.
We adopt the hierarchical localization pipeline HLoc~\cite{hloc}, varying only the local feature extraction stage by using different detectors and their original or enhanced descriptors. For Aachen, we set the maximum image side length to 1,024 pixels and retrieve the top 30 reference images per query. For InLoc, we use a maximum side length of 1,600 pixels and retrieve the top 20 reference images.

\noindent\textbf{Metrics.}
We report the percentage of query images localized within specified translation and rotation error thresholds. For Aachen, the thresholds are $(0.25\,\mathrm{m}, 2^\circ)$, $(0.5\,\mathrm{m}, 5^\circ)$, and $(5\,\mathrm{m}, 10^\circ)$. For InLoc, the thresholds are $(0.25\,\mathrm{m}, 10^\circ)$, $(0.5\,\mathrm{m}, 10^\circ)$, and $(1\,\mathrm{m}, 10^\circ)$.

\noindent\textbf{Results.}
Tab.~\ref{tab:visual_localization} shows that Booster++ substantially improves visual localization performance. On Aachen, severe illumination changes make nighttime localization particularly challenging, yet Booster++ achieves leading results among the compared methods. On InLoc, repetitive structures and textureless regions often introduce ambiguities in local feature matching. By incorporating structured contextual information, Booster++ notably improves the performance of lightweight descriptors such as ALIKE and XFeat, enabling more reliable localization in challenging indoor environments.

\begin{figure}[t]
    \centering
    \includegraphics[width=\linewidth]{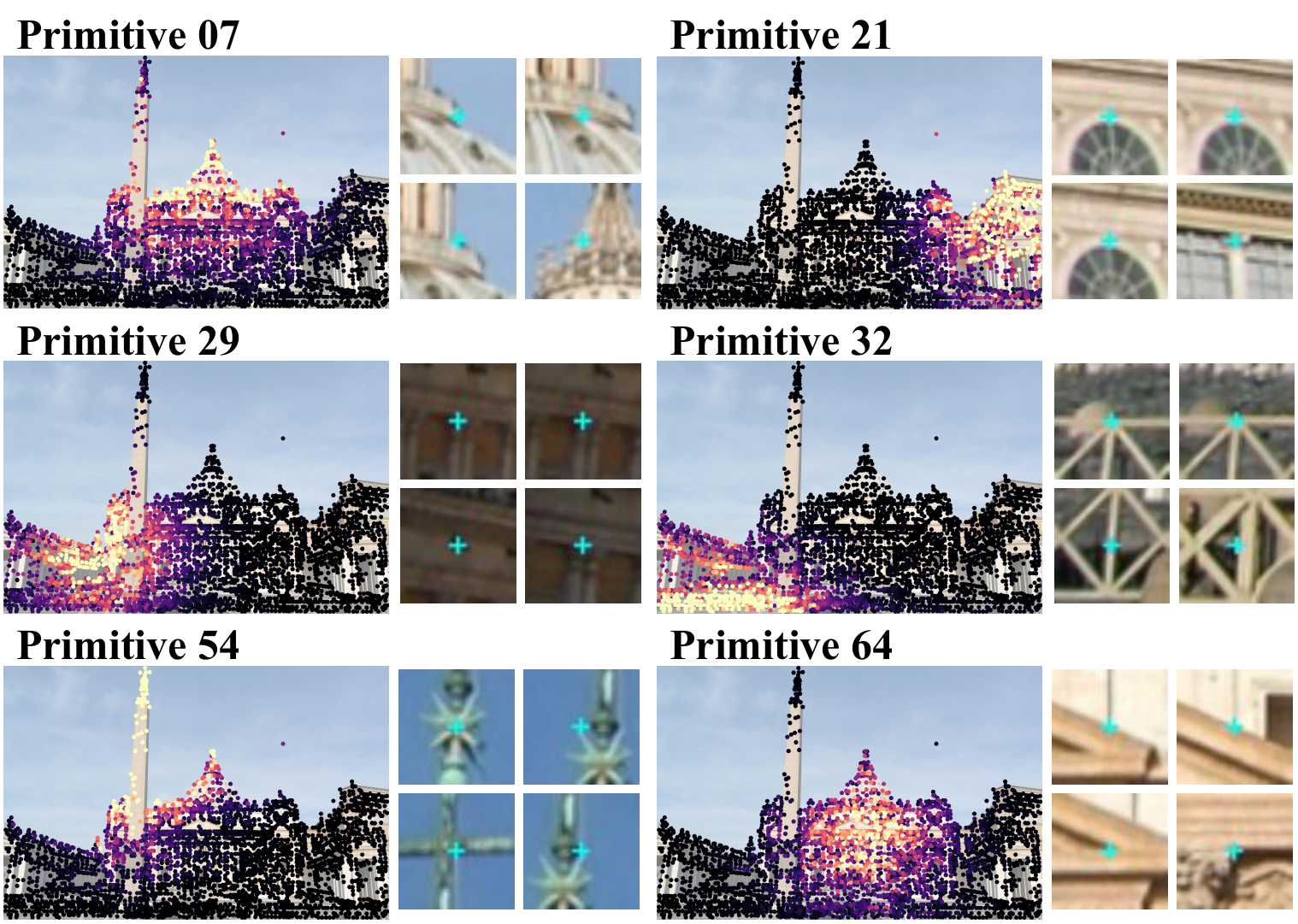}
    \caption{\textbf{Visualization of contextual primitives.} Spatial responses of representative contextual primitives from the same image, together with the local patches showing the strongest responses. Different primitives exhibit distinct response patterns. Cyan crosses indicate keypoint locations.}
    \label{fig:contextual_primitives}
\end{figure}

\begin{table}[!t]
\centering
\caption{\textbf{Ablation study on MegaDepth-1500 using SuperPoint~\cite{detone2018superpoint} descriptors.}}
\label{tab:ablation}
\footnotesize
\setlength{\tabcolsep}{4pt}
\renewcommand{\arraystretch}{0.9}
\begin{tabular*}{\columnwidth}{@{\extracolsep{\fill}}lccc@{}}
\toprule
\textbf{Strategy}
& \textbf{AUC@5$^\circ$}
& \textbf{AUC@10$^\circ$}
& \textbf{AUC@20$^\circ$} \\
\midrule
Default
& \textbf{51.2} & \textbf{64.2} & \textbf{74.2} \\
\midrule
Softmax Assignment
& 50.7 & 63.7 & 73.8 \\
w/o Dustbin
& 50.1 & 63.4 & 73.4 \\
w/o Primitive Interaction
& 49.1  &  62.0 &  71.8 \\
\midrule
w/o Assignment Prior
& 49.9  & 63.5  & 73.6 \\
w/o Similarity Term
& 49.9  &  63.2 & 73.1  \\
Uniform Retrieval
& 49.4 & 62.9 & 73.0 \\
\bottomrule
\end{tabular*}
\end{table}


\subsection{Ablation Study}
We investigate architectural design through the ablations summarized in Tab.~\ref{tab:ablation}, with additional ablations and model scaling analysis provided in the supplementary material.
For context construction, independent softmax assignment lacks the mass balancing of OT, resulting in slightly lower AUC scores. Removing the dustbin degrades performance, as features with ambiguous associations must be assigned to regular primitives. Moreover, primitive interaction enables information exchange across feature groups, improving the resulting context representation. For context retrieval, the assignment prior and similarity term jointly characterize feature-to-primitive associations, and removing either reduces accuracy. The results of uniform retrieval further support the benefit of feature-specific context selection.

\noindent\textbf{Contextual primitive visualization.}
As shown in Fig.~\ref{fig:contextual_primitives}, local patches with strong responses to the same primitive share similar appearance structures, suggesting that the learned primitives organize local features into groups with coherent visual patterns.

\subsection{Computational Efficiency}
We evaluate deployment efficiency on an Intel Core i7-13700 CPU and the GPU of an NVIDIA Jetson AGX Orin 64GB (30W mode). As shown in Tab.~\ref{tab:efficiency}, Booster++ achieves the lowest reported inference latency, with an approximately fourfold speedup over FeatureBooster at larger keypoint counts. This efficiency benefits from modeling context interactions among a set of contextual primitives rather than directly among all local features. These results demonstrate that Booster++ achieves a favorable balance between accuracy and computational efficiency.

\begin{table}[t]
\centering
\caption{\textbf{Comparison of computational efficiency.} All results are for SuperPoint~\cite{detone2018superpoint} descriptors. CPU latency is not reported for Desc++ due to the lack of CPU inference support in its implementation. Best results are in bold.}
\label{tab:efficiency}
\small
\setlength{\tabcolsep}{4pt}
\renewcommand{\arraystretch}{0.8}
\resizebox{\columnwidth}{!}{
\begin{tabular}{lccc}
\toprule
\textbf{Metrics}
& \textbf{FeatureBooster}~\cite{wang2022featurebooster}
& \textbf{Desc++}~\cite{Desc++}
& \textbf{Booster++ (Ours)} \\
\midrule
\textit{Params (M)} & 5.12 & 2.44 & \textbf{2.38} \\
\midrule
\multicolumn{4}{l}{\textit{FLOPs (G)}} \\
N=1024 & 10.51 & 5.12 & \textbf{2.67} \\
N=2048 & 21.01 & 10.24 & \textbf{5.16} \\
N=4096 & 42.03 & 20.50 & \textbf{10.16} \\
N=8192 & 84.06 & 40.99 & \textbf{20.14} \\
\midrule
\multicolumn{4}{l}{\textit{CPU inference time (ms)}} \\
N=1024 & 83.12 \textpm{} 2.04 & -- & \textbf{23.47 \textpm{} 0.65} \\
N=2048 & 185.08 \textpm{} 4.99 & -- & \textbf{44.39 \textpm{} 0.31} \\
N=4096 & 383.96 \textpm{} 8.21 & -- & \textbf{87.30 \textpm{} 2.62} \\
N=8192 & 833.07 \textpm{} 8.21 & -- & \textbf{179.25 \textpm{} 5.65} \\
\midrule
\multicolumn{4}{l}{\textit{GPU inference time (ms)}} \\
N=1024 & 25.74 \textpm{} 0.16 & 13.77 \textpm{} 0.56 & \textbf{13.06 \textpm{} 0.25} \\
N=2048 & 48.52 \textpm{} 0.65 & 25.06 \textpm{} 0.67 & \textbf{15.29 \textpm{} 0.50} \\
N=4096 & 90.87 \textpm{} 0.60 & 46.92 \textpm{} 0.76 & \textbf{23.39 \textpm{} 0.44} \\
N=8192 & 170.48 \textpm{} 0.48 & 89.74 \textpm{} 0.68 & \textbf{43.81 \textpm{} 0.49} \\
\bottomrule
\end{tabular}
}
\end{table}

\section{Conclusion}
We presented Booster++, a lightweight framework for local descriptor enhancement. Our approach introduces a novel way of organizing context through interacting primitives, enabling each descriptor to selectively retrieve relevant information. Experiments demonstrate that Booster++ improves performance across different types of descriptors and vision tasks while requiring less computation than existing methods and enabling real-time descriptor enhancement on edge devices.  We believe this work can contribute to the development of efficient local feature matching systems across various computer vision applications.

\section*{LLM Usage Statement}
OpenAI's ChatGPT was used to assist with literature exploration, language refinement, and drafting and revising selected manuscript passages. It was also used to assist with checking references and manuscript consistency. All AI-assisted content was reviewed and verified by the authors, who remain responsible for the scientific contributions, experiments, results, and conclusions of this work.

{
    \small
    \bibliographystyle{ieeenat_fullname}
    \bibliography{main}
}

\clearpage
\appendix
\maketitlesupplementary

\setcounter{figure}{0}
\setcounter{table}{0}
\setcounter{equation}{0}

\renewcommand{\thefigure}{S\arabic{figure}}
\renewcommand{\thetable}{S\arabic{table}}
\renewcommand{\theequation}{S\arabic{equation}}

This supplementary material for Booster++ is organized as follows: Sec.~\ref{sec:sup_implementation} provides further implementation details. 
Sec.~\ref{sec:sup_ablation} presents additional ablation studies. Secs.~\ref{sec:sup_extractors} and \ref{sec:sup_matchers} provide comparisons with advanced feature extractors and learning-based matchers, respectively. 
Sec.~\ref{sec:sup_visualizations} presents additional analyses and visualizations of context learning, descriptor discriminability, and failure cases, while Sec.~\ref{sec:sup_qualitative} provides additional qualitative matching results across different datasets.

\section{Further Implementation Details}
\label{sec:sup_implementation}
\subsection{Local Feature Extraction}
For learning-based feature extractors, we use publicly available pretrained weights. SuperPoint~\cite{detone2018superpoint} uses a detection threshold of 0.01 and an NMS radius of 4 pixels. For ALIKE~\cite{Zhao2022ALIKE}, we adopt the Tiny variant with a detection threshold of 0.2 and an NMS radius of 2 pixels. XFeat~\cite{potje2024xfeat} operates in its sparse feature extraction mode, with a detection threshold of 0.05 and an NMS radius of 2 pixels. For SIFT~\cite{Sift}, we adopt the COLMAP~\cite{sfm} implementation with standard $\ell_2$-normalized descriptors rather than RootSIFT~\cite{rootsift}. For ORB~\cite{orb}, we use the ORB-SLAM2~\cite{ORB-SLAM2} extractor with an eight-level image pyramid, a scale factor of 1.2, and initial/minimum FAST thresholds of 20/7, retaining its original keypoint selection and spatial distribution strategy.

\subsection{Descriptor Enhancement}
For Booster++, we use the descriptor-specific architectures and training settings described in the main paper and
evaluate the final training checkpoints. For FeatureBooster~\cite{wang2022featurebooster} and Desc++~\cite{Desc++}, we use their publicly available implementations and pretrained models. Direct comparisons among enhancement methods are conducted using ORB, SIFT, and SuperPoint. For ALIKE-Tiny and XFeat, we compare the original descriptors with those enhanced by our method, as the released repositories of FeatureBooster and Desc++ do not provide pretrained models for these configurations.

\subsection{RANSAC Threshold}
Following XFeat~\cite{potje2024xfeat}, we search for the optimal RANSAC threshold separately for each method in relative pose and homography estimation. 
For relative pose estimation, we set the maximum number of RANSAC iterations to 1000 and the confidence to 0.99999. 
For homography estimation, we use 2000 iterations and a confidence of 0.995. 
For visual localization, we retain the default settings of HLoc~\cite{hloc}, 
using RANSAC thresholds of 12 and 48 pixels for Aachen Day-Night v1.1~\cite{zhang2021reference} and InLoc~\cite{Taira_2018_CVPR}, respectively.

\subsection{Computational Cost Measurement}

\noindent\textbf{Parameter counts and FLOPs.}
We report the number of learnable parameters and theoretical forward-pass FLOPs under a consistent counting convention. Each multiply--accumulate operation is counted as two FLOPs, while element-wise arithmetic and special functions are assigned unit cost. In addition to convolutions and matrix multiplications, we account for floating-point operations in normalization, softmax, pooling, interpolation, keypoint postprocessing, and method-specific operations such as Sinkhorn iterations and selective state updates. Internal image transformations and descriptor sampling are included, with resizing or padding evaluated at the actual processed resolution. Non-floating-point operations, including comparisons, sorting, indexing, and type conversions, as well as memory transfers and external image loading and resizing, are excluded.  We further report the parameter counts and FLOPs of the original feature extractors and their corresponding Booster++ models in Tab.~\ref{tab:sup_descriptor_cost}.

\noindent\textbf{Inference latency.}
We measure inference latency with a batch size of 1, using FP32 precision for neural network inference. Neural networks are set to evaluation mode with gradient computation disabled. After 20 warm-up iterations, we measure the wall-clock time over 500 runs, with device synchronization applied where necessary. We report the mean and standard deviation in milliseconds. External image loading and geometric verification are excluded.

\begin{table}[t]
\centering
\caption{\textbf{Parameter counts and FLOPs of original feature extractors and Booster++ across different descriptors.} FLOPs are measured for a single image with 4096 keypoints, using an input resolution of $900\times1200$ for feature extraction. SIFT and ORB have no learnable parameters, and their extraction FLOPs are not reported.}
\label{tab:sup_descriptor_cost}
\setlength{\tabcolsep}{4pt}
\renewcommand{\arraystretch}{1.1}
\resizebox{\columnwidth}{!}{
\begin{tabular}{lcccc}
\toprule
& \multicolumn{2}{c}{Feature Extractor}
& \multicolumn{2}{c}{Booster++} \\
\cmidrule(lr){2-3}
\cmidrule(lr){4-5}
Descriptors & Params (M) & FLOPs (G) & Params (M) & FLOPs (G) \\
\midrule
SuperPoint & 1.30 & 183.28 & 2.38 & 10.16 \\
ALIKE        & 0.08 & 15.22 & 0.63 & 3.03 \\
XFeat      & 0.66 & 9.24 & 0.63 & 3.03 \\
SIFT       & 0 & -- & 0.65 & 3.18 \\
ORB        & 0 & -- & 2.45 & 10.71 \\
\bottomrule
\end{tabular}
}
\end{table}

\section{Additional Ablation Studies}
\label{sec:sup_ablation}
\subsection{Design Choices and Parameter Settings}
As shown in Tab.~\ref{tab:additional_ablations}, we conduct additional ablations. Learnable Fourier encoding helps capture fine-grained variations in keypoint geometry. Assignment refinement further updates feature-to-primitive associations using the constructed primitives, yielding primitive representations that better reflect the visual content of each image.

The temperature controls the sharpness of similarity-based assignment and retrieval. 
We share the temperature parameter between the two stages to simplify hyperparameter tuning.
Smaller temperatures encourage more concentrated associations but may amplify minor similarity differences, whereas larger temperatures weaken the distinction between relevant and irrelevant primitives. 
A moderate temperature therefore offers a better balance.

Finally, increasing the dustbin mass reduces the contribution of potentially informative features to regular primitives, consequently degrading matching accuracy.

\begin{table}[t]
\centering
\caption{\textbf{Additional ablation results on MegaDepth-1500~\cite{li2018megadepth}.} All experiments use SuperPoint~\cite{detone2018superpoint} descriptors.}
\label{tab:additional_ablations}
\setlength{\tabcolsep}{5pt}
\renewcommand{\arraystretch}{1.1}
\resizebox{\columnwidth}{!}{
\begin{tabular}{lccc}
\toprule
Settings & AUC@5$^\circ$ & AUC@10$^\circ$ & AUC@20$^\circ$ \\
\midrule
Default
& 51.2 & 64.2 & 74.2 \\
\midrule
w/o Fourier Encoding
& 50.8 & 64.2 & 74.0 \\
w/o Assignment Refinement
& 50.1 & 63.5 & 73.8 \\
\midrule
$\tau=\tau_r=0.03$
& 49.6 & 63.0 & 73.3 \\
$\tau=\tau_r=0.05$
& 49.9 & 63.3 & 73.4 \\
$\tau=\tau_r=0.07$
& 51.1 & 64.2 & 74.2 \\
$\tau=\tau_r=0.15$
& 50.4 & 63.3 & 73.3 \\
$\tau=\tau_r=0.3$
& 49.7 & 63.4 & 73.6 \\
\midrule
$\rho=0.3$
& 49.3 & 62.7 & 72.7 \\
\bottomrule
\end{tabular}
}
\end{table}

\subsection{Model Scaling Analysis}
We investigate the effect of model capacity on descriptor enhancement. As shown in Tab.~\ref{tab:model_scaling}, larger models do not always yield better performance, with M64-C256 achieving the highest accuracy across all AUC thresholds. 
Meanwhile, M32-C128 achieves competitive performance with fewer parameters and FLOPs, making it a viable option for deployment under tighter resource constraints.

\begin{table}[t]
\centering
\caption{\textbf{Model scaling analysis on MegaDepth-1500~\cite{li2018megadepth}.} $M$ denotes the number of contextual primitives, and $C$ denotes the feature embedding dimension. All experiments use SuperPoint~\cite{detone2018superpoint} descriptors, with FLOPs measured at 4096 keypoints.}
\label{tab:model_scaling}
\setlength{\tabcolsep}{3pt}
\renewcommand{\arraystretch}{1.1}
\resizebox{\columnwidth}{!}{
\begin{tabular}{lccccc}
\toprule
Models & AUC@5$^\circ$ & AUC@10$^\circ$ & AUC@20$^\circ$ & Params (M) & FLOPs (G) \\
\midrule
M16-C64
&  49.0 &  62.0 &  72.0 & 0.22  &  1.17 \\
M32-C128
&  51.0 &  63.6 &  73.5 & 0.68  & 3.20  \\
M64-C256
& 51.2 &  64.2 &  74.2 & 2.38  & 10.16  \\
M128-C384
& 50.1 & 63.3  & 73.7  &  5.35 & 23.69  \\
\bottomrule
\end{tabular}
}
\end{table}

\subsection{Keypoint Count Analysis}
\begin{figure*}[t]
    \centering
    \includegraphics[width=\textwidth]{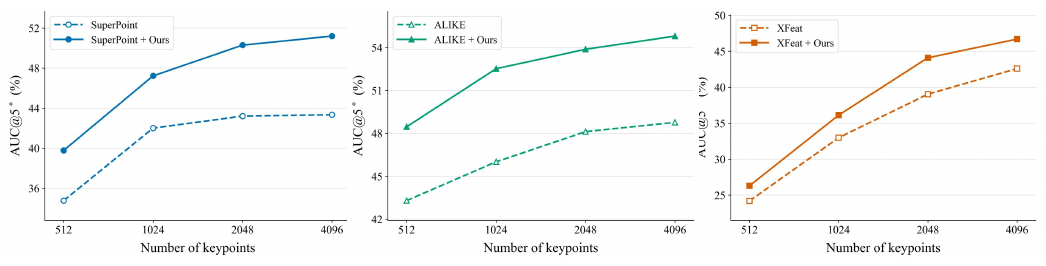}
    \caption{\textbf{Performance across different keypoint counts on MegaDepth-1500~\cite{li2018megadepth}.} 
    We report AUC@5$^\circ$ for original and enhanced descriptors.}
    \label{fig:sup_keypoint_counts}
\end{figure*}

We further evaluate the effect of keypoint counts on matching performance. 
As shown in Fig.~\ref{fig:sup_keypoint_counts}, the performance gains from Booster++ generally become more pronounced as the number of keypoints increases. A larger set of local features enables the construction of richer contextual primitives, providing diverse contextual information for feature-specific retrieval.

\section{Comparison with Feature Extractors}
\label{sec:sup_extractors}
We further compare Booster++ with a broader range of advanced sparse feature extractors on MegaDepth-1500~\cite{li2018megadepth}, reporting parameter counts, FLOPs, and inference latency, as shown in Tab.~\ref{tab:sup_extractors}. All methods use MNN matching to establish feature correspondences. Booster++ consistently improves lightweight feature extractors, enabling them to approach or even surpass more computationally demanding methods. In particular, ALIKE enhanced by Booster++ outperforms DISK across all AUC thresholds and achieves performance close to DeDoDe-V2-B. Although RDD achieves higher accuracy, it requires approximately 49 times the FLOPs of ALIKE + Booster++ and incurs substantially higher inference latency.

\begin{table}[t]
\centering
\caption{\textbf{Comparison with advanced feature extractors on MegaDepth-1500~\cite{li2018megadepth}.} FLOPs are measured for a single image with 4096 keypoints, using an input resolution of $900\times1200$ for feature extraction. Inference latency is measured per image on an NVIDIA GeForce RTX 5070 Ti GPU, excluding feature matching. Within each group, the best results are in bold and the second-best are underlined.}
\label{tab:sup_extractors}
\setlength{\tabcolsep}{3pt}
\renewcommand{\arraystretch}{1.1}
\resizebox{\columnwidth}{!}{
\begin{tabular}{lcccccc}
\toprule
Methods & AUC@5$^\circ$ & AUC@10$^\circ$ & AUC@20$^\circ$ & Params (M) & FLOPs (G) & Latency (ms) \\
\midrule
SuperPoint~\cite{detone2018superpoint}
& 43.3 & 56.7 & 66.9 & 1.30 & 183.28 & 16.97 $\pm$ 0.16 \\
ALIKE~\cite{Zhao2022ALIKE}
& 48.8 & 61.4 & 71.0 & \textbf{0.08} & \underline{15.22} & \underline{7.85 $\pm$ 0.06} \\
XFeat~\cite{potje2024xfeat}
& 42.6 & 56.1 & 67.2 & \underline{0.66} & \textbf{9.24} & \textbf{3.62 $\pm$ 0.08} \\
DISK~\cite{tyszkiewicz2020disk}
& 54.7 & 66.6 & 75.4 & 1.09 & 706.85 & 57.82 $\pm$ 0.28 \\
DeDoDe-V2-B~\cite{edstedt2024dedode,edstedt2024dedodev2}
& \underline{57.2} & \underline{68.8} & \underline{77.6} & 28.08 & 2228.05 & 295.05 $\pm$ 1.23 \\
RIPE~\cite{RIPE}
& 55.9 & 67.1 & 75.7  & 14.81  & 1216.73 &  170.75 $\pm$ 0.33  \\
RDD~\cite{RDD}
& \textbf{60.9} & \textbf{74.0} & \textbf{83.2} & 32.90 & 895.22 & 178.79 $\pm$ 1.16 \\
\midrule
SuperPoint + Ours
& \underline{51.2} & \underline{64.2} & \underline{74.2} & 3.68 & 193.44 & 18.77 $\pm$ 0.24 \\
ALIKE + Ours
& \textbf{54.8} & \textbf{67.4} & \textbf{77.1} & \textbf{0.71} & \underline{18.25} & \underline{9.25 $\pm$ 0.11} \\
XFeat + Ours
& 46.7 & 60.5 & 71.4 & \underline{1.29} & \textbf{12.27} & \textbf{4.94 $\pm$ 0.05} \\
\bottomrule
\end{tabular}
}
\end{table}

\begin{figure*}[t]
    \centering
    \includegraphics[width=\textwidth]{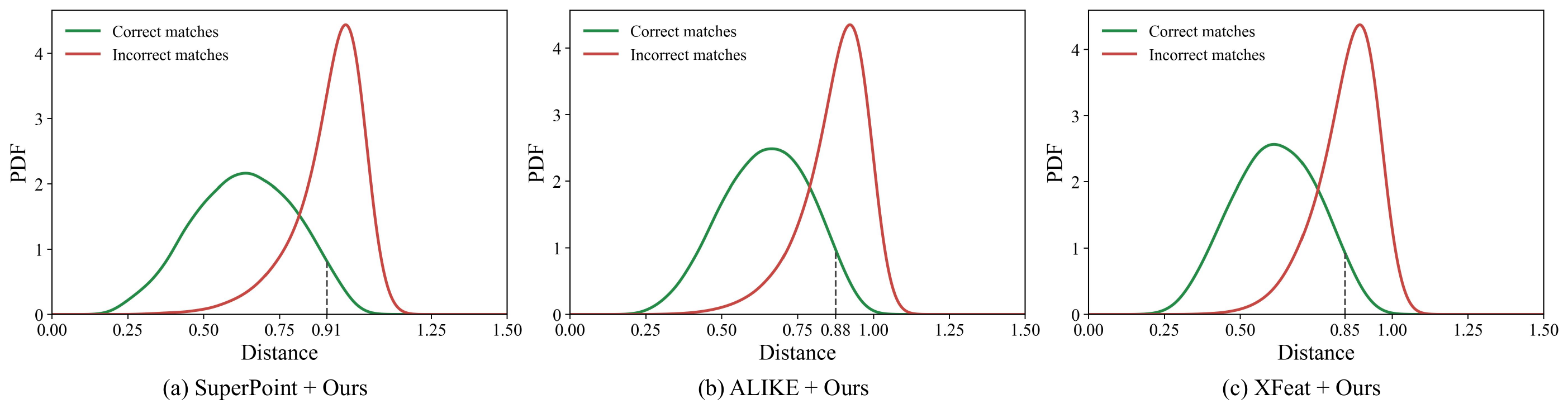}
    \caption{\textbf{Distance distributions of correct and incorrect matches.} We visualize the descriptor distance distributions of geometrically correct and incorrect mutual nearest-neighbor matches for (a) SuperPoint, (b) ALIKE, and (c) XFeat enhanced by Booster++. Green and red curves represent correct and incorrect matches, respectively.}
    \label{fig:sup_distance}
\end{figure*}

\section{Comparison with Learning-based Matchers}
\label{sec:sup_matchers}
We further compare Booster++ with learning-based matchers. For enhanced descriptors, we apply MNN matching with distance thresholds, while SuperGlue and LightGlue use their respective learned matching mechanisms. To determine the thresholds, we sample image pairs from the training set and select the smallest distance threshold that retains at least 95\% of geometrically correct mutual nearest-neighbor candidate matches. As illustrated in Fig.~\ref{fig:sup_distance}, the resulting thresholds are 0.91, 0.88, and 0.85 for SuperPoint, ALIKE, and XFeat enhanced by Booster++, respectively. 
As shown in Tab.~\ref{tab:sup_matcher}, SuperGlue and LightGlue, which explicitly model cross-image feature interactions, achieve higher pose estimation accuracy. In contrast, Booster++ enhances descriptors independently for each image and uses simple MNN matching without modifying the downstream matching pipeline. 
This also leads to lower computational costs and inference latency.
Among the enhanced feature configurations, ALIKE + Booster++ achieves the highest accuracy, further narrowing the gap to learning-based matching methods.

\begin{table}[t]
\centering
\caption{\textbf{Comparison with learning-based matchers on MegaDepth-1500~\cite{li2018megadepth}.} FLOPs and latency are measured per image pair, covering feature extraction, descriptor enhancement when applicable, and feature matching. Each image has a resolution of $900\times1200$ with 4096 keypoints. Inference latency is measured on an NVIDIA GeForce RTX 5070 Ti GPU. Within each group, the best results are in bold and the second-best are underlined.}
\label{tab:sup_matcher}
\setlength{\tabcolsep}{3pt}
\renewcommand{\arraystretch}{1.1}
\resizebox{\columnwidth}{!}{
\begin{tabular}{lcccccc}
\toprule
Methods & AUC@5$^\circ$ & AUC@10$^\circ$ & AUC@20$^\circ$ & Params (M) & FLOPs (G) & Latency (ms) \\
\midrule
SuperPoint + Ours
& \underline{53.1} & \underline{66.6} & \underline{76.6} & 3.68 & 395.46 & 37.74 $\pm$ 0.24 \\
ALIKE + Ours
& \textbf{57.9} & \textbf{70.8} & \textbf{80.2} & \textbf{0.71} & \underline{38.66} & \underline{19.12 $\pm$ 0.16} \\
XFeat + Ours
& 48.1 & 62.3 & 73.6 & \underline{1.29} & \textbf{26.71} & \textbf{10.90 $\pm$ 0.43} \\
\midrule
SuperPoint~\cite{detone2018superpoint} + SuperGlue~\cite{sarlin2020superglue}
& \textbf{62.6} & \textbf{76.1} & \textbf{85.9} & \underline{13.32} & \underline{1215.95} & \underline{272.91 $\pm$ 0.33} \\
SuperPoint~\cite{detone2018superpoint} + LightGlue~\cite{lindenberger2023lightglue}
& \underline{62.1} & \underline{76.0} & \underline{85.6} & \textbf{13.15} & \textbf{867.78} & \textbf{92.16 $\pm$ 1.76} \\
\bottomrule
\end{tabular}
}
\end{table}

\section{Additional Analyses and Visualizations}
\label{sec:sup_visualizations}
\subsection{Feature-specific Context Retrieval}
\begin{figure*}[t]
    \centering
    \includegraphics[width=\textwidth]{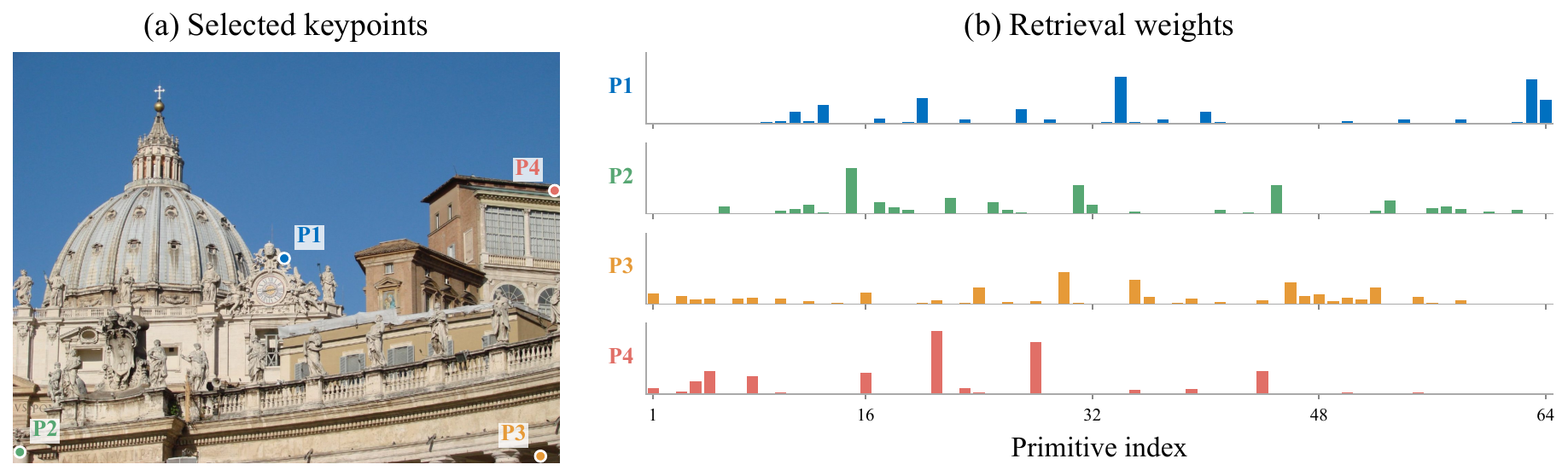}
    \caption{\textbf{Visualization of feature-specific context retrieval.} (a) Selected keypoints in an input image. (b) Their corresponding retrieval weights over contextual primitives. Different keypoints exhibit distinct retrieval weight distributions.}
    \label{fig:sup_context_retrieval}
\end{figure*}

We visualize the retrieval weights of individual local features over the contextual primitives to illustrate how Booster++ selectively retrieves feature-specific contextual information. As shown in Fig.~\ref{fig:sup_context_retrieval}, different keypoints exhibit distinct retrieval weight distributions, assigning higher weights to contextual primitives that represent visual patterns relevant to their respective features.

\subsection{Contextual Primitive Interaction}
\begin{figure}[t]
    \centering
    \includegraphics[width=\linewidth]{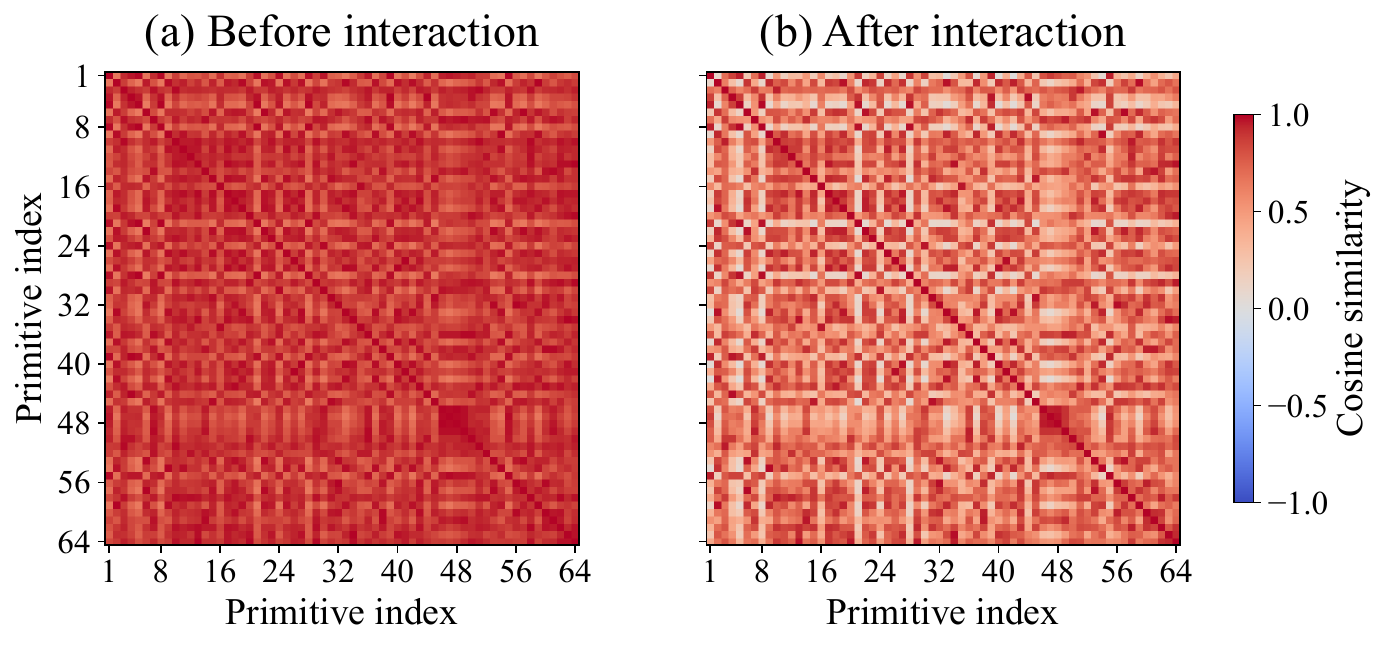}
    \caption{\textbf{Visualization of contextual primitive interaction.} Pairwise cosine similarities among contextual primitives (a) before and (b) after primitive interaction. The initially high similarities become more differentiated after interaction.}
    \label{fig:sup_primitive_interaction}
\end{figure}
We visualize the pairwise cosine similarities among contextual primitives before and after primitive interaction. As shown in Fig.~\ref{fig:sup_primitive_interaction}, the primitives exhibit generally high pairwise similarities before interaction, whereas their similarity patterns become more differentiated afterward. 
By facilitating information exchange among primitives, this interaction refines their representations of visual patterns.

\subsection{Descriptor Discriminability}
\begin{figure}[t]
    \centering
    \includegraphics[width=\linewidth]{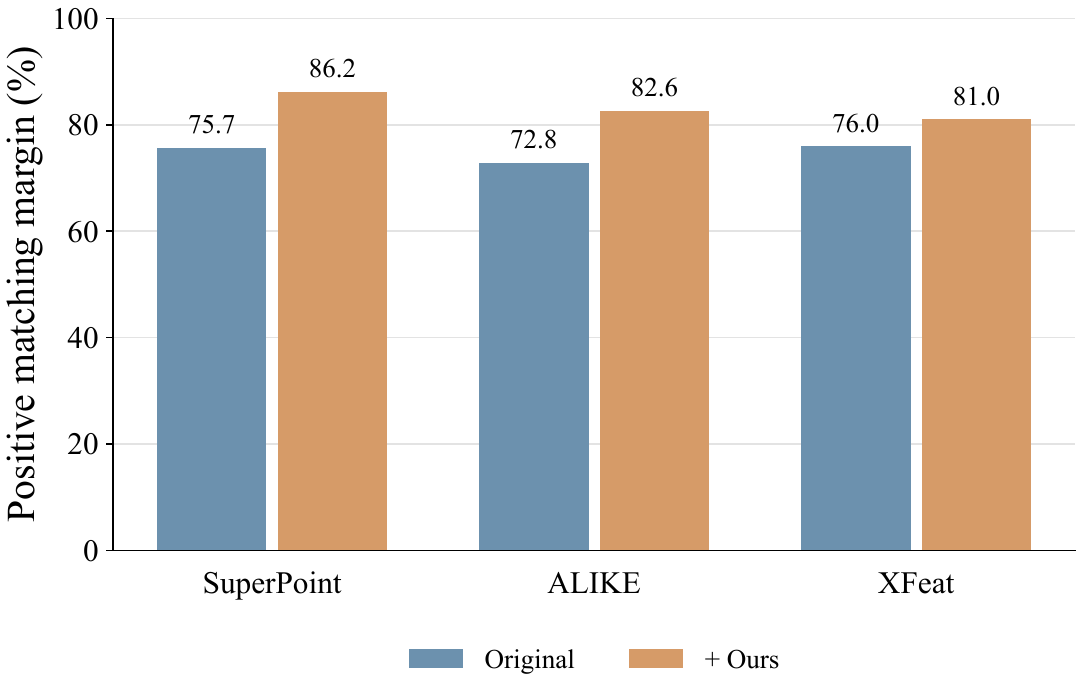}
    \caption{\textbf{Comparison of positive matching margin ratios.} Enhanced descriptors exhibit a higher proportion of positive matching margins, indicating improved descriptor discriminability.}
    \label{fig:sup_margin}
\end{figure}

We evaluate descriptor discriminability on MegaDepth-1500~\cite{li2018megadepth} using the matching margin, 
defined as the distance to the nearest incorrect candidate minus that to the correct correspondence. 
A positive margin indicates that the correct correspondence is ranked ahead of all incorrect candidates. 
As shown in Fig.~\ref{fig:sup_margin}, the enhanced descriptors exhibit a higher proportion of positive matching margins, 
indicating improved descriptor discriminability.

\begin{figure}[t]
    \centering
    \includegraphics[width=\linewidth]{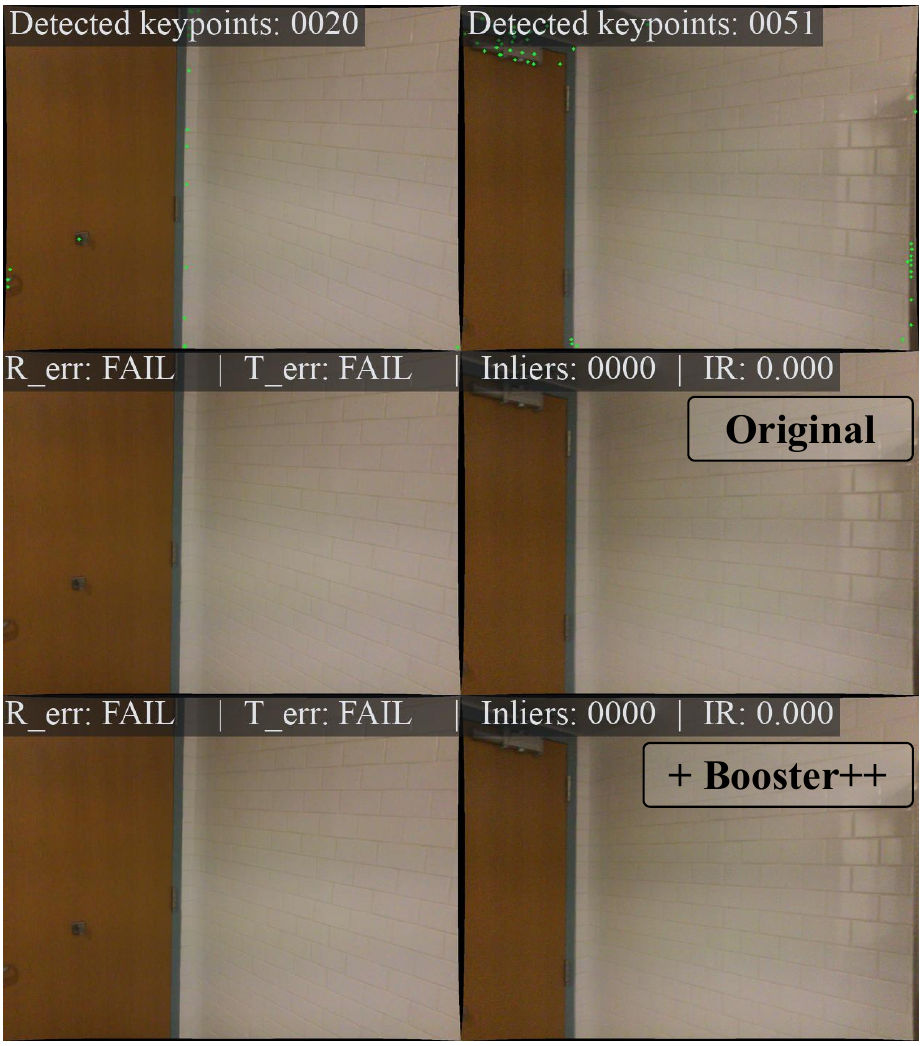}
    \caption{\textbf{Failure case of descriptor enhancement.} When the base feature extractor fails to detect sufficient reliable keypoints, descriptor enhancement cannot recover the missing visual information needed to establish reliable correspondences.}
    \label{fig:sup_failure_case}
\end{figure}

\subsection{Failure Case Analysis}
\label{sec:sup_failure_case}
We further present a representative failure case to illustrate a limitation of descriptor enhancement. 
As shown in Fig.~\ref{fig:sup_failure_case}, the base feature extractor detects very few keypoints in this scene with limited visual texture, making it difficult to establish sufficient reliable correspondences even after enhancement. Although Booster++ improves the discriminability of existing descriptors, its effectiveness remains dependent on the quality of the input local features. When the feature extractor fails to detect sufficient informative keypoints, descriptor enhancement cannot recover the missing visual information. This limitation is inherent to the descriptor enhancement paradigm rather than specific to Booster++.

\section{Additional Qualitative Results}
\label{sec:sup_qualitative}
\begin{figure*}[t]
    \centering
    \includegraphics[width=\textwidth]{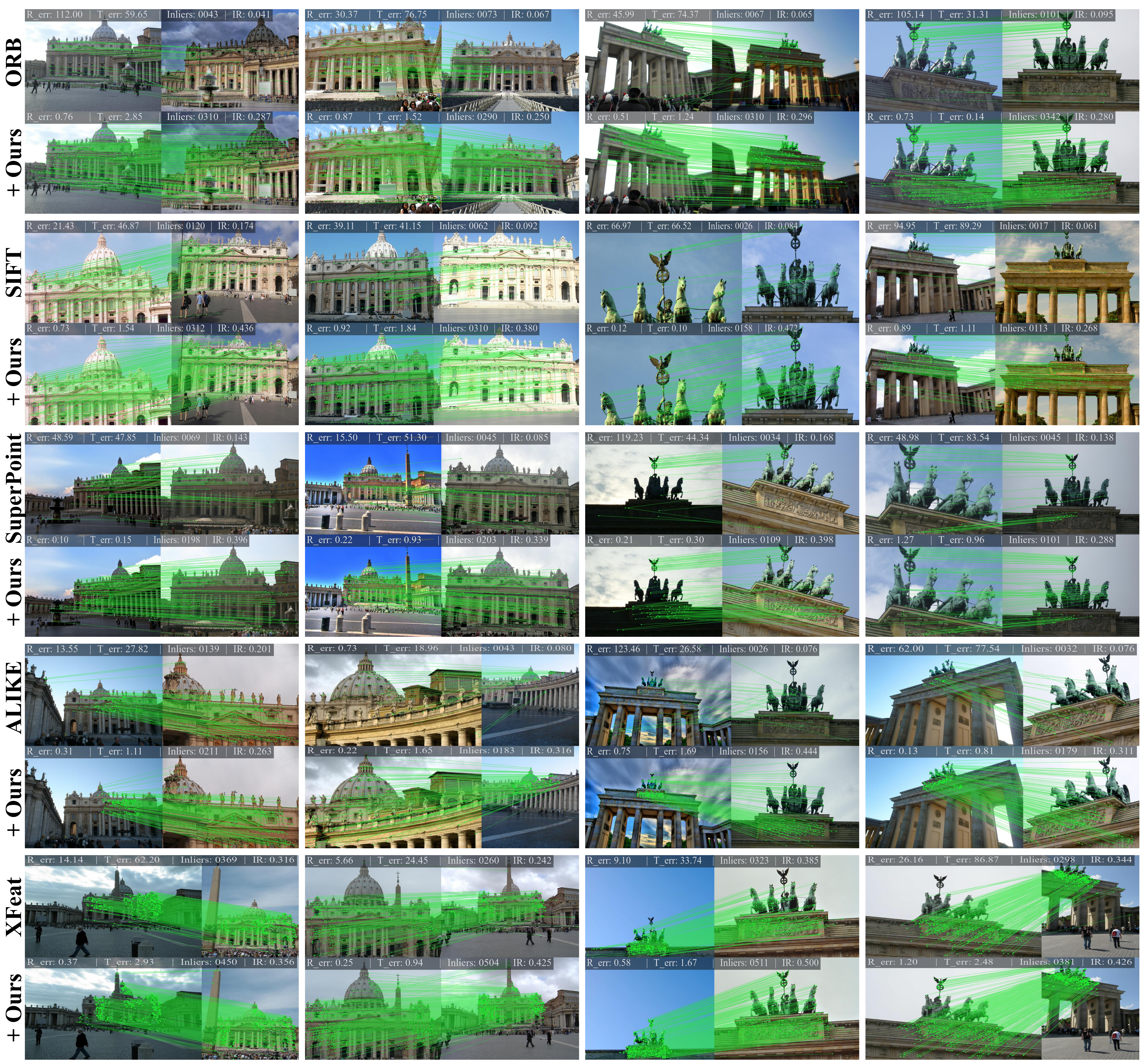}
    \caption{\textbf{Additional qualitative results on MegaDepth-1500~\cite{li2018megadepth}.}}
    \label{fig:sup_megadepth}
\end{figure*}

\begin{figure*}[t]
    \centering
    \includegraphics[width=\textwidth]{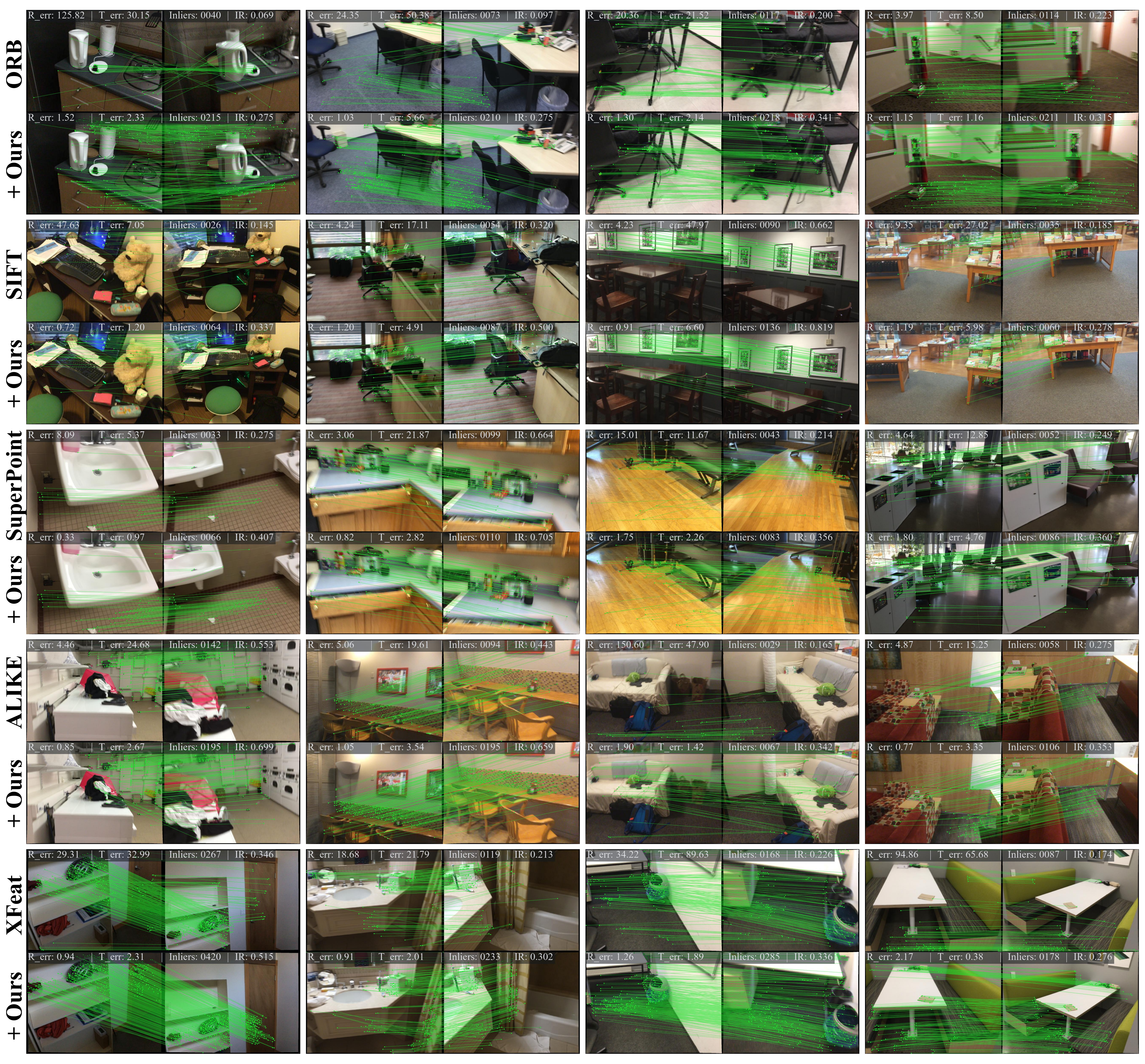}
    \caption{\textbf{Additional qualitative results on ScanNet-1500~\cite{dai2017scannet}.} }
    \label{fig:sup_scannet}
\end{figure*}

\begin{figure*}[t]
    \centering
    \includegraphics[width=\textwidth]{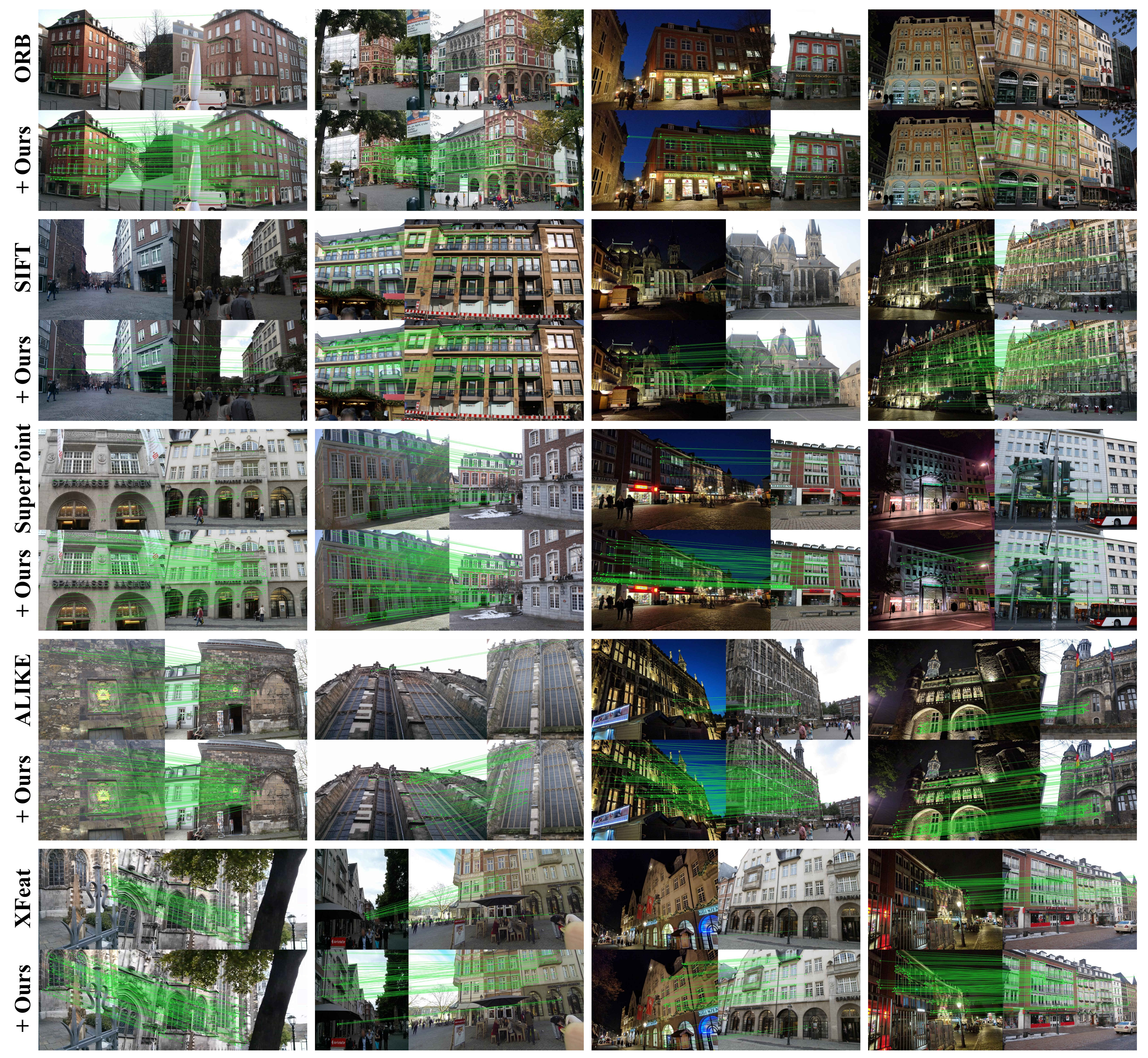}
    \caption{\textbf{Additional qualitative results on Aachen Day-Night v1.1~\cite{zhang2021reference}.}}
    \label{fig:sup_aachen}
\end{figure*}

\begin{figure*}[t]
    \centering
    \includegraphics[width=\textwidth]{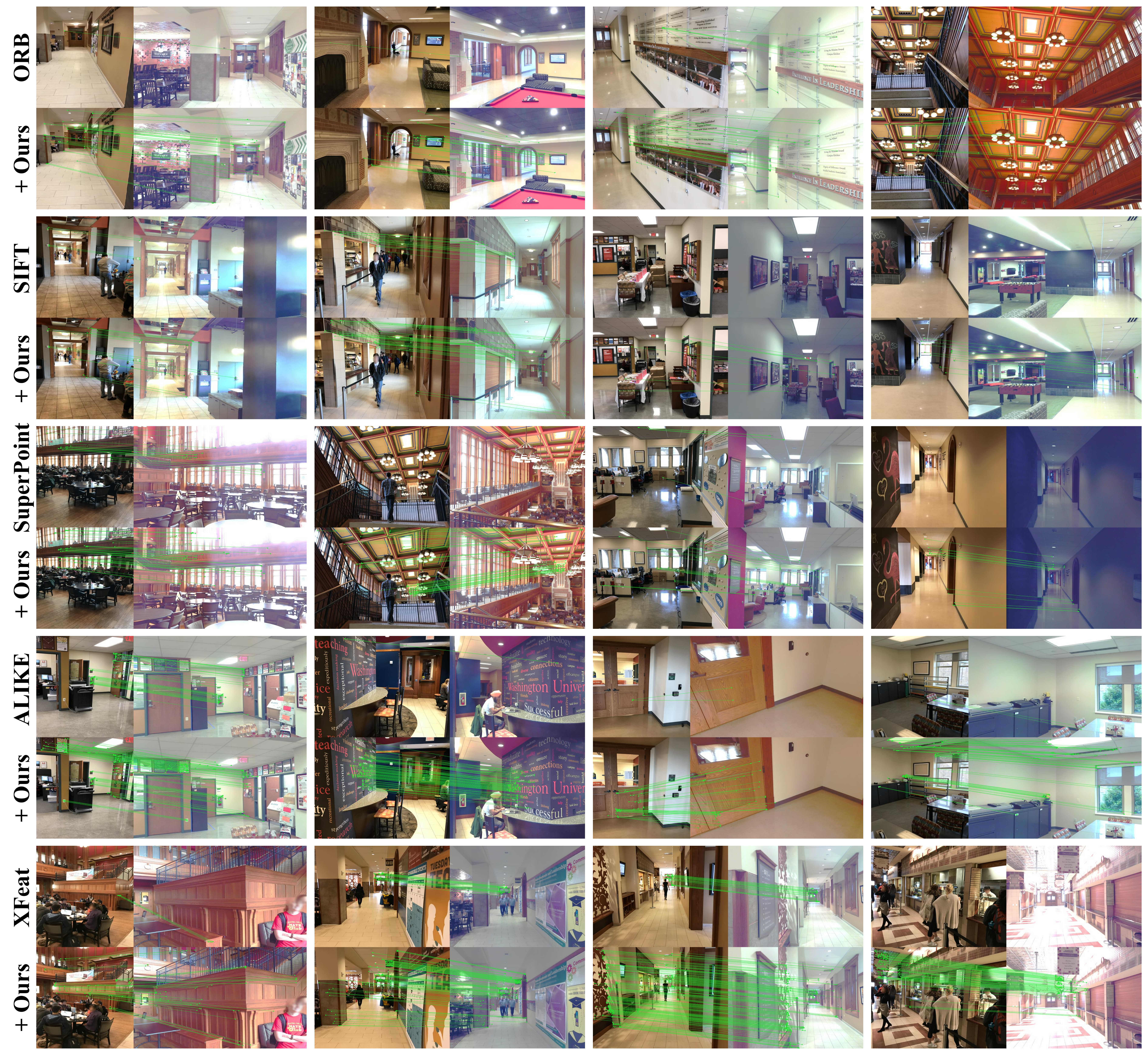}
    \caption{\textbf{Additional qualitative results on InLoc~\cite{Taira_2018_CVPR}.}}
    \label{fig:sup_inloc}
\end{figure*}

We provide additional qualitative matching results on MegaDepth-1500~\cite{li2018megadepth}, 
ScanNet-1500~\cite{dai2017scannet}, Aachen Day-Night v1.1~\cite{zhang2021reference}, and InLoc~\cite{Taira_2018_CVPR} in Figs.~\ref{fig:sup_megadepth}, \ref{fig:sup_scannet}, \ref{fig:sup_aachen}, and \ref{fig:sup_inloc}, respectively. 
Across diverse indoor and outdoor scenes, Booster++ generally produces more geometrically consistent correspondences, 
demonstrating its effectiveness under challenging matching conditions.

\end{document}